\documentclass[10pt,twocolumn,letterpaper]{article}

\usepackage{cvpr}              
\definecolor{cvprblue}{rgb}{0.21,0.49,0.74}
\usepackage[pagebackref,breaklinks,colorlinks,allcolors=cvprblue]{hyperref}
\usepackage{graphicx}
  \usepackage{cuted}
  \usepackage{caption}
  \usepackage{booktabs}
\usepackage{makecell}
\usepackage{graphicx}
\usepackage[table]{xcolor}
\usepackage{multirow}
\usepackage{booktabs}
\usepackage{multirow}
\usepackage{xcolor}
\usepackage{colortbl}
\usepackage{fontawesome5}
\usepackage{amsmath,amssymb}
\usepackage{adjustbox}

\definecolor{VenueGray}{RGB}{118,118,118}
\definecolor{AwareColor}{RGB}{91,80,151}
\definecolor{AgnosticColor}{RGB}{40,105,101}
\definecolor{VanillaGray}{RGB}{244,244,244}
\definecolor{OursBlue}{RGB}{235,243,250}
\definecolor{GainRed}{RGB}{190,45,45}

\newcommand{\venue}[1]{\,{\scriptsize\textcolor{VenueGray}{(#1)}}}
\newcommand{\qaware}{\textcolor{AwareColor}{\faCrosshairs}}
\newcommand{\qagnostic}{\textcolor{AgnosticColor}{\faLayerGroup}}

\newcommand{\best}[1]{\textbf{#1}}
\newcommand{\second}[1]{\underline{#1}}

\newcommand{\rere}{\textbf{\texttt{Re2Re}}\xspace}

\definecolor{oursgreen}{RGB}{232,247,232}
\def\confName{CVPR}
\def\confYear{2027}

\title{Reconstruct to Retain:\\ Reinforced Visual Token Compression via Semantics-Preserving Rewards}

\author{
Xinwei Long$^{1}$\thanks{Work done during Xinwei Long's internship at KlingAI Research.} \quad
Jiankang Chen$^{1}$ \quad
Bin Wen$^{1}$\thanks{Bin Wen is the corresponding author and project lead.} \quad
Kaiyu Jiang$^{1}$ \quad
Changyi Liu$^{1}$ \quad
Tianke Zhang$^{1}$ \\
Haonan Fan$^{1}$ \quad
Yingxin Li$^{1}$ \quad
Haoyu Zhang$^{1}$ \quad
Hongyi Fu$^{1}$ \quad
Jianxiong Wang$^{1}$ \\
Xu Wang$^{1}$ \quad
Xuanyu Zheng$^{1}$ \quad
Muxi Diao$^{1}$ \quad
Lele Yang$^{1}$ \quad
Tingting Gao$^{1}$ \\
$^{1}$KlingAI Research \\
{\small\ttfamily longxw22@mails.tsinghua.edu.cn, \{chenjiankang,wenbin\}@kling.ai}
}

\begin{document}
\maketitle
\begingroup
\preCutedStrip{\vskip -42pt\relax}
\begin{strip}
      \centering
      \includegraphics[width=\textwidth]{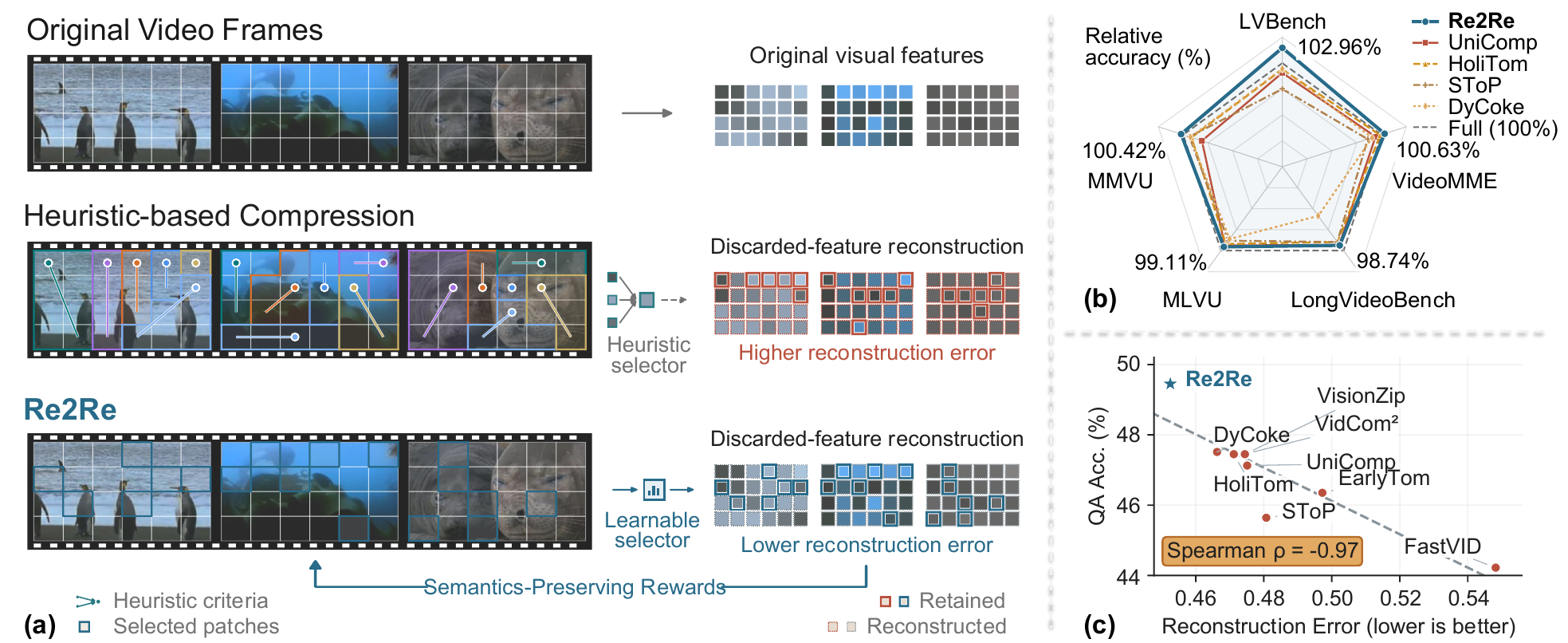}
      \captionsetup{hypcap=false}
      \captionof{figure}{
      \textbf{(a)} \rere learns which visual tokens to retain by rewarding accurate reconstruction of discarded features.
  \textbf{(b)} With only 40\% of visual tokens, \rere retains near-full accuracy and outperforms the compared baselines across five benchmarks.
  \textbf{(c)} Lower reconstruction error strongly correlates with higher QA accuracy, supporting feature reconstruction as a learning signal for token compression.
      }
      \label{fig:motivation}
  \end{strip}
  \endgroup
\begin{abstract}
  Long-video understanding incurs high inference costs due to visual token redundancy. Visual token compression mitigates these costs by retaining a representative subset of tokens, typically employing attention or similarity as heuristics for importance.
  Ideally, the retained subset should preserve the visual information contained in the discarded tokens; however, such heuristic scores often fail to align with this objective. 
  Rather than relying on these ad-hoc criteria,
  a more direct approach is to evaluate information preservation via feature reconstruction, utilizing the reconstruction error as a learning signal to guide token selection.
  Building on this insight, we introduce \rere, which \textbf{Re}constructs discarded visual features to learn how to \textbf{Re}tain optimal visual tokens.
  We first train a masked feature reconstruction model to predict missing visual features from a visible token subset.
  Subsequently, we freeze this model to serve as a reward model to train a lightweight selector via reinforcement learning that assigns higher rewards to subsets with lower reconstruction error.
  At inference, the selector scores all visual tokens in a single forward pass and feeds the selected features directly to the language model.
  Experiments across diverse model families and video benchmarks show that \rere preserves accuracy, even outperforming uncompressed baselines in several settings, while achieving a \textbf{4.32}$\times$ end-to-end speedup with a marginal compression overhead of 87ms.
  Furthermore, \rere generalizes effectively across model sizes within the same  family, enabling plug-and-play selector transfer without retraining.

\end{abstract}    

\section{Introduction}
\label{sec:introduction}

Long-video understanding~\cite{qian2024streaming,ICLR2026_221b2665,ICLR2026_2aebc17b,ICLR2026_fa1cfe4e,NEURIPS2025_d285ab51,xiao2026staying,long2025adsqa,wang2026askstreamaskproactivelyuncertainty} has become a key capability of multimodal large language models (MLLMs), but processing large numbers of redundant visual tokens leads to high inference costs. 
To reduce this cost, visual token compression~\cite{NEURIPS2024_194fa453,yang2025visionzip,ICLR2026_a0698477,Du_2026_CVPR,Li_2026_CVPR,11093270} retains only a small representative subset of visual tokens. 
Ideally, the retained subset should preserve the visual information carried by the discarded tokens;
however, selecting an optimal subset directly remains a challenging combinatorial problem. 
Most existing methods rely on training-free heuristics, such as feature similarity~\cite{yuan2026unicomp,Fu_2025_ICCV}, attention weights~\cite{yang2025visionzip,zhang2024sparsevlm,lu2026flexselect}, or linear/subspace approximation~\cite{Ma_2026_CVPR,lee2026movingdiversityvisualtoken}, to estimate token importance.
Despite their success, these heuristics face two major constraints. 
First, they often depend on architecture-specific signals~\cite{Wang_2025_ICCV,tao2025dycoke,ICLR2025_98a5c047} that are unavailable in recent MLLMs equipped with CLS-free vision encoders~\cite{tschannen2025siglip} or linear-full hybrid attention. 
Second, these heuristic scores serve only as indirect proxies for token importance and lack an explicit, task-agnostic measure of how effectively the retained subset preserves the original visual representation after pruning~\cite{wen2025stop,yuan2026unicomp}.
These limitations pose a key question: 
\textit{Can we learn an architecture-agnostic visual token selector for advanced MLLMs (e.g., Qwen3.5) that directly optimizes the visual information retained after pruning?}

Our core insight is to supervise token selection directly via the reconstruction error of discarded visual features. 
Specifically, given a retained subset, a pretrained reconstruction module predicts the missing visual features from the preserved tokens. 
A lower reconstruction error directly indicates higher fidelity in preserving the visual information of discarded tokens. 
Unlike heuristic proxy scores, this error provides a direct, quantitative measure of representation quality after pruning. 
Furthermore, since this reconstruction signal is derived purely from visual feature space, token selection is decoupled from both architecture-specific signals and text queries. 
Consequently, the reconstruction error serves as an effective scalar reward to guide the learning of discrete token selection.

Building on this insight, we introduce \rere, which learns to \textbf{Re}tain visual tokens by \textbf{Re}constructing discarded visual features.
Specifically, we first train a masked feature reconstruction model on features extracted from a frozen visual encoder. 
We then freeze this model and convert its reconstruction error into a reward for each candidate token subset. 
Since hard token selection is discrete and cannot be directly optimized via gradient descent, we train the selector using group-relative reinforcement learning (RL)~\cite{shao2024deepseekmathpushinglimitsmathematical,zhang2025survey,lin2026tgrltemperaturegroupedreinforcementlearning} by comparing candidate subsets under the identical retention budget. 
The selector learns nested subsets across retention budgets, ensuring that a larger budget extends the smaller-budget selection. 
At inference, the reconstruction model is removed, leaving solely the lightweight selector to score all visual tokens in a single parallel forward pass. 
The selected original features are then passed directly to the LLM. 
Overall, 
\rere adopts a fully self-supervised training pipeline, requiring neither task-relevant data nor external annotations.

Experiments across multiple MLLMs show that \rere preserves video understanding accuracy while reducing inference cost. 
The evaluation covers three model sizes of the recent hybrid-attention Qwen3.5 family~\cite{qwen3.5} and the earlier MLLM Qwen2.5-VL~\cite{qwen2.5,bai2025qwen25vltechnicalreport} across five established long-video benchmarks.
At 10\%, 25\%, and 40\% token retention, \rere preserves accuracy and even outperforms uncompressed models in several settings. 
It achieves a $4.32\times$ end-to-end speedup and a marginal compression overhead of 87 ms. 
Within the Qwen3.5 family, a selector trained with the 0.8B model transfers directly to 35B-A3B without retraining, supporting plug-and-play deployment. 


\noindent Our main contributions can be summarized as follows:
\begin{itemize}
\item \textbf{Reconstruction as Direct Pruning Supervision.}
To our knowledge, we are the first to use discarded-feature reconstruction error from a pretrained feature reconstructor as direct supervision for semantics-preserving visual token compression in long-video understanding.

\item \textbf{Learnable Token Selection via RL.}
We introduce \rere, a lightweight visual token selector optimized via RL with semantics-preserving rewards, entirely free from architecture-specific or hand-crafted heuristics.

\item\textbf{Transferable and Scalable Video Compression.}
Empirical results validate that \rere preserves or improves accuracy while reducing inference cost, supporting zero-shot transfer across model scales within the same family.

\end{itemize}

\section{Related Work}
Long-video understanding~\cite{song2024moviechat,he2024ma,weng2024longvlm,wang2025videollamb,chen2026streamingtom,shao2025eventvad}
requires MLLMs~\cite{qwen3.5,xiao2026adapting,xiao2026rethinking,long2025retrieval,yao2026lens} to capture visual details~\cite{long2024generative} and temporal
relations~\cite{song2024moviechat,ren2024timechat,zeng2025timesuite}.
Context window extension~\cite{zhang2024long,chen2025longvila,long2026guiding} is
costly, while frame sampling~\cite{yu2025frame,wang2025videotree,tan2024koala}
and spatial pooling~\cite{xu2024pllava} may discard visual evidence.
Visual token compression~\cite{bolya2022token,ye2025voco,yang2025pvc,shang2025llava,li2025tokenpacker,Wu_2026_CVPR,shao2025survey}
aims to reduce token counts while preserving visual information.

\begin{figure*}[t]
      \centering
      \includegraphics[width=\textwidth]{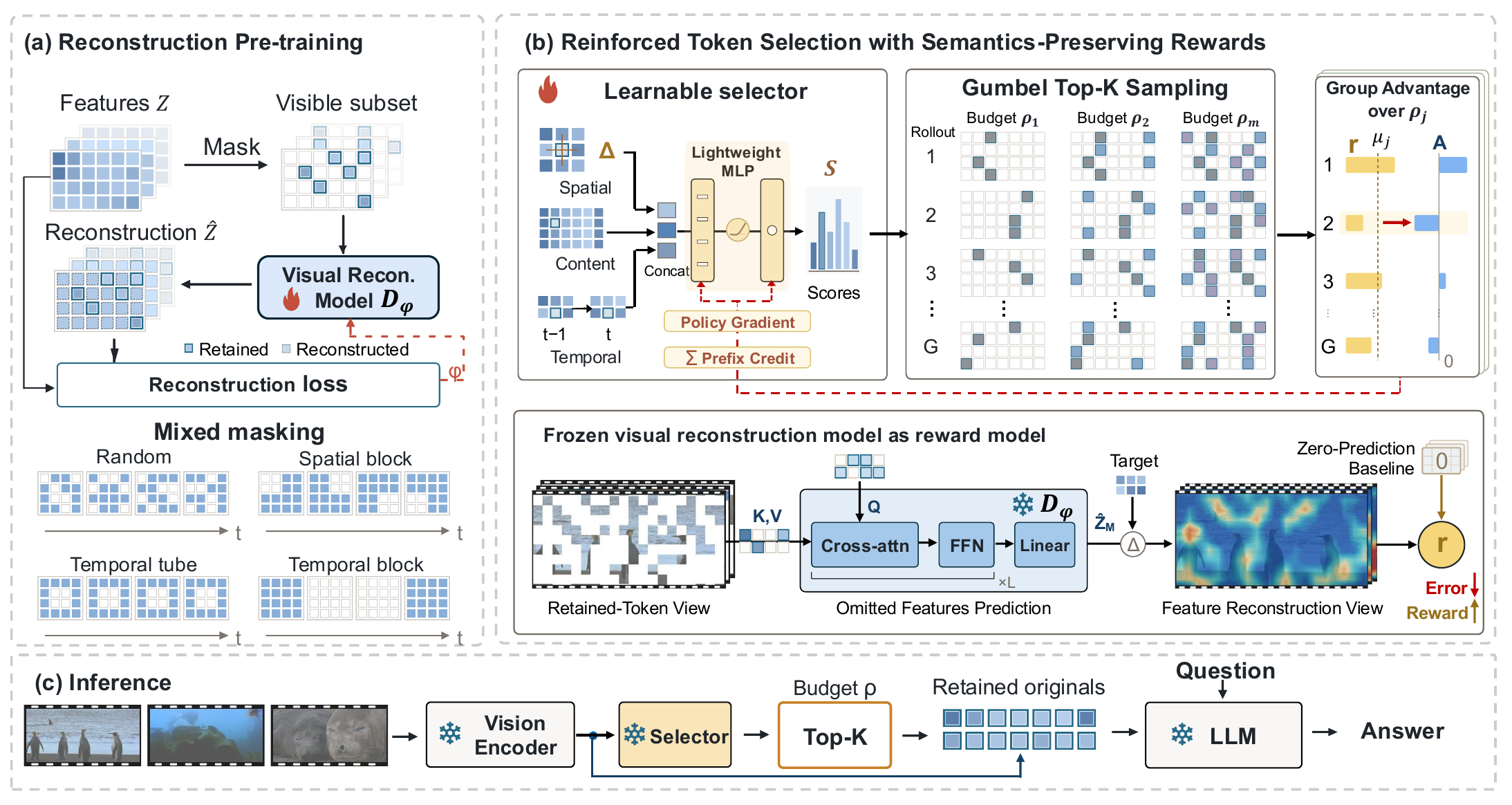}
      \caption{Overview of \rere. 
      \textbf{(a)} We pretrain a visual reconstruction model to predict masked visual features.
  \textbf{(b)} We train the selector through RL using semantics-preserving rewards from the frozen reconstruction model.
  \textbf{(c)} At inference, the selector scores visual tokens in one forward pass and feeds the selected features directly to the LLM.
      }
      \label{fig:framework}
  \end{figure*}

Visual token compression methods vary along two main dimensions:
compression stage and text-query dependence.
By compression stage, visual tokens can be compressed before the
LLM~\cite{yang2025visionzip,tao2025dycoke,shao2026holitom} (i.e., pre-LLM),
within its layers~\cite{chen2024image,ye2025fit,xing2024pyramiddrop,zhang2024sparsevlm}
(i.e., intra-LLM), or at both stages.
Intra-LLM methods that rely on intermediate attention
maps~\cite{chen2024image,xing2024pyramiddrop,zhang2024sparsevlm}
require partial LLM computation before compression and may need
adaptation for hybrid linear--full attention architectures.
Pre-LLM compression reduces the token count before LLM processing.
By text-query dependence, methods can be query-aware or query-agnostic.
Query-aware compression~\cite{cao2023pumer,li2025inference,lu2026flexselect} selects
relevant visual tokens using text-guided
scoring~\cite{zhang2024sparsevlm}, retrieval~\cite{khaki2025sparsevila},
or pruning~\cite{huang2025prunevid}.
For example, DyCoke~\cite{tao2025dycoke} uses query-aware KV-cache
pruning, while HoliTom~\cite{shao2026holitom} and EarlyTom~\cite{earlytom} use
query-aware token merging within the LLM.
However, query-dependent compression has to wait for the query and may
need to be repeated for different questions about the same video.
In contrast, query-agnostic methods select or merge tokens based on
visual content alone~\cite{alvar2025divprune,zhang2025beyond,cho2026floc},
allowing visual tokens to be compressed in advance and reused across
queries.
Among these methods, VisionZip~\cite{yang2025visionzip} selects dominant
tokens based on vision encoder attention and merges contextual tokens.
VidCom$^2$~\cite{liu2025video} and UniComp~\cite{yuan2026unicomp} use visual uniqueness to guide token allocation
and compression.
FastVID~\cite{shen2026fastvid} prunes tokens based on temporal segments
and token density, while SToP~\cite{kim2026sink} suppresses sink tokens during spatial and
temporal pruning.
Learnable methods instead optimize compression modules or selection
policies from data~\cite{ye2025atp}.
Some methods~\cite{li2025tokenpacker,chen2026craft} learn to aggregate visual
tokens, while
SCORE~\cite{wang2026dynamic} learns token selection using caption-based
rewards.
SCORE's reward requires caption annotations. 
Moreover, SCORE is hard to reproduce due to the lack of publicly available code.
Our method instead uses feature reconstruction error as a self-supervised reward for learning query-agnostic token retention, without captions or other external supervision.

\section{Methodology}

\label{sec:method_overview}

\subsection{Problem Formulation}
  \label{sec:problem_formulation}
  Given a video \(V=(v_1,\ldots,v_T)\), a frozen visual encoder \(E\)
extracts \(N\) \(d\)-dimensional tokens per frame, producing
\(X=E(V)=[X_1,\ldots,X_T]\in\mathbb{R}^{T\times N\times d}\).
Each token is indexed by
\((t,n)\in\mathcal{I}=\{1,\ldots,T\}\times\{1,\ldots,N\}\),
where \(t\) and \(n\) denote its frame and spatial position,
respectively.
The corresponding spatiotemporal coordinates are denoted by
\(p_{t,n}\), with \(P=\{p_{t,n}\}_{(t,n)\in\mathcal{I}}\)
collecting the coordinates of all tokens.
We consider retention budgets
\(\mathcal{B}=\{\rho_1,\ldots,\rho_m\}\), where
\(0<\rho_1<\cdots<\rho_m\leq1\).
For each budget \(\rho_j\), let \(\mathcal{K}_j\subseteq\mathcal{I}\)
and \(\mathcal{M}_j=\mathcal{I}\setminus\mathcal{K}_j\) denote the
retained and omitted token indices, respectively.
Let \(\mathcal{Q}(\mathcal{K}_j;X)\) measure the information preserved
by the retained tokens relative to the full feature tensor \(X\).
The retained sets satisfy
\(\mathcal{K}_1\subseteq\cdots\subseteq\mathcal{K}_m\), allowing
each larger budget to extend the preceding selection.
Under exact token budgets, the optimal sets solve
\begin{equation}
\label{eq:problem_formulation}
\begin{aligned}
\{\mathcal{K}_j^\star\}_{j=1}^{m}
={}& \arg\max_{\{\mathcal{K}_j\subseteq\mathcal{I}\}_{j=1}^{m}}
\sum_{j=1}^{m}\mathcal{Q}(\mathcal{K}_j;X) \\
\mathrm{s.t.}\quad
&|\mathcal{K}_j|=\lfloor\rho_jTN\rfloor,\quad j=1,\ldots,m.
\end{aligned}
\end{equation}
The selection process uses only the visual features \(X\) and the
retention budgets \(\mathcal{B}\), without access to the text query
\(q\).
At budget \(\rho_j\), the compressed representation consists of the
retained features \(X_{\mathcal{K}_j}\) and their coordinates
\(P_{\mathcal{K}_j}\), preserving their order in the original visual
sequence.
\rere defines \(\mathcal{Q}\) through self-supervised feature
reconstruction, without requiring task labels or text annotations.

\subsection{Visual Reconstruction Reward Model}
\label{sec:reconstruction_reward}

Inspired by MAE~\cite{he2022masked} and VideoMAE~\cite{tong2022videomae}, we treat pruned tokens as masked tokens
and reconstruct their encoder features rather than raw pixels, aligning
the reconstruction objective with the visual feature provided to
the LLM.
As shown in Figure~\ref{fig:framework},
we apply a fixed feature normalization \(\tau\) to obtain
\(Z=\tau(X)\), which provides both the retained inputs and
the omitted reconstruction targets.
Given a sampled partition \((\mathcal{K},\mathcal{M})\), the reconstruction model
\(D_\phi\) predicts the omitted features from the retained features
and the positions of both sets:
\begin{equation}
\label{eq:feature_reconstruction}
\widehat{Z}_{\mathcal{M}}
=
D_{\phi}\!\left(
Z_{\mathcal{K}},
P_{\mathcal{K}},
P_{\mathcal{M}}
\right).
\end{equation}
Here, \(Z_{\mathcal{M}}\) serves only as the reconstruction target.

Specifically, \(D_\phi\) is a lightweight cross-attention architecture that
builds memory from retained features and queries from omitted positions.
The memory \(H_{\mathcal{K}}\) and initial queries
\(H_{\mathcal{M}}^{(0)}\) are defined as
\begin{equation}
\label{eq:decoder_inputs}
\begin{aligned}
H_{\mathcal{K}}
&=
\operatorname{Proj}_{\mathrm{in}}(Z_{\mathcal{K}})
+
\operatorname{PE}(P_{\mathcal{K}}),\\
H_{\mathcal{M}}^{(0)}
&=
e_{\mathrm{mask}}
+
\operatorname{PE}(P_{\mathcal{M}}),
\end{aligned}
\end{equation}
where \(\operatorname{Proj}_{\mathrm{in}}\) is a learned linear
projection, \(\operatorname{PE}\) is a fixed spatiotemporal positional
encoding, and \(e_{\mathrm{mask}}\) is a shared learnable mask embedding.
Each block updates the queries by cross-attending to the fixed
memory.
A feed-forward network then processes each query independently, without
self-attention among the queries.
A final linear projection maps the queries to the \(d\)-dimensional
visual feature space, yielding \(\widehat{Z}_{\mathcal{M}}\).

To expose \(D_\phi\) to diverse omission patterns induced by token
pruning, we train it with four complementary mask geometries.
Random masks remove scattered tokens, requiring recovery from the
remaining video context.
Spatial block masks remove contiguous regions within a frame, requiring
recovery from the surrounding spatial context.
Temporal tube masks remove the same spatial region across frames,
preventing direct recovery from the corresponding locations in
neighboring frames.
Temporal block or frame-drop masks remove contiguous temporal segments,
requiring reconstruction from context outside the missing interval.
We train \(D_\phi\) by minimizing the reconstruction loss over omitted
tokens:
\begin{equation}
\label{eq:reconstruction_objective}
\mathcal{L}_{\mathrm{rec}}(\phi)
=
\mathbb{E}_{V}
\mathbb{E}_{(\mathcal{K},\mathcal{M})\sim p_{\mathrm{mask}}(\cdot\mid V)}
\left[
\frac{1}{|\mathcal{M}|}
\sum_{i\in\mathcal{M}}
\ell(\hat{z}_i,z_i)
\right].
\end{equation}
Here, \(p_{\mathrm{mask}}\) is the mask sampling distribution, and
\(\ell\) is the Smooth L1 loss averaged over feature channels.
Only \(\phi\) is optimized; \(E\) and \(\tau\) are fixed to keep the
reconstruction target space unchanged.

After training, we freeze \(D_\phi\) and use its reconstruction error
to evaluate candidate token subsets.
Given a partition \((\mathcal{K},\mathcal{M})\), we define the
full-sequence reconstruction distortion as
\begin{equation}
\label{eq:reconstruction_distortion}
\mathcal{D}_{\phi}(\mathcal{K},\mathcal{M})
=
\frac{1}{TN}
\sum_{i\in\mathcal{M}}
\ell(\hat{z}_i,z_i).
\end{equation}
The distortion is averaged over all \(TN\) tokens, with retained
tokens contributing zero.
We normalize the distortion using the zero-prediction baseline
\(\mathcal{D}_0(X)=\frac{1}{TN}\sum_{i\in\mathcal{I}}\ell(0,z_i)\),
which is shared across all candidate subsets of the same video.
The reward is
\begin{equation}
\label{eq:reconstruction_reward}
R_\phi(\mathcal{K},\mathcal{M})
=
1-
\frac{
\mathcal{D}_\phi(\mathcal{K},\mathcal{M})
}{
\max\!\left(\mathcal{D}_0(X),\epsilon\right)
},
\end{equation}
where \(\epsilon>0\) ensures numerical stability; for the same video,
lower distortion yields a higher reward.
The information-preservation score in Eq.~\eqref{eq:problem_formulation}
is \(\mathcal{Q}(\mathcal{K};X)
=R_\phi(\mathcal{K},\mathcal{I}\setminus\mathcal{K})\).

\begin{table*}[t]
\centering
\caption{
Comparison of video token compression methods on Qwen3.5-9B. 
\rere performs consistently well across benchmarks, achieves the SOTA average score at all budgets, and outperforms the Vanilla on several settings. The \qaware\ icon denotes query-aware methods, while \qagnostic\ denotes query-agnostic methods. 
Bold and underlining mark the best and second-best query-agnostic results per budget, respectively.
}
\label{tab:main_comparison}

\small
\setlength{\tabcolsep}{3.4pt}
\renewcommand{\arraystretch}{1.10}

\begin{adjustbox}{max width=\textwidth,center}
\begin{tabular}{@{}lcccccccccccc@{}}
\toprule
\multirow{2}{*}{\textbf{Method}} &
\multirow{2}{*}{\textbf{Type}} &
\multirow{2}{*}{\shortstack{\textbf{Token}\\\textbf{Budget}}} &
\multirow{2}{*}{\textbf{LVBench}} &
\multicolumn{4}{c}{\textbf{VideoMME}} &
\multirow{2}{*}{\shortstack{\textbf{LongVideo}\\\textbf{Bench}}} &
\multirow{2}{*}{\shortstack{\textbf{MLVU}}} &
\multirow{2}{*}{\textbf{MMVU}} &
\multirow{2}{*}{\shortstack{\textbf{Avg.}\\\textbf{Score}}} &
\multirow{2}{*}{\shortstack{\textbf{Acc.}\\\textbf{(\%)}}}
\\
\cmidrule(lr){5-8}
& & & &
\textbf{Overall} &
\textbf{Short} &
\textbf{Medium} &
\textbf{Long} &
& & & &
\\
\midrule

\rowcolor{VanillaGray}
Vanilla
& --
& \textbf{100\%}
& 48.03
& 70.92
& 82.11
& 71.33
& 59.33
& 64.92
& 77.64
& 76.32
& 67.57
& 100.00
\\
\midrule

DyCoke~\cite{tao2025dycoke}\venue{CVPR'25}
& \qaware
& \multirow{9}{*}{\textbf{40\%}}
& 47.51
& 69.59
& 80.00
& 69.22
& 59.56
& 59.54
& 75.48
& 75.20
& 65.46 & 96.89
\\

HoliTom~\cite{shao2026holitom}\venue{NeurIPS'25}
& \qaware
&
& 47.45
& 70.74
& 81.67
& 70.44
& 60.11
& 63.58
& 76.40
& 75.04
& 66.64 & 98.63 
\\

EarlyTom~\cite{earlytom}\venue{CVPR'26}
& \qaware
&
& 46.35
& 69.04
& 80.67
& 68.44
& 58.00
& 63.65
& 74.47
& 74.56
& 65.61 & 97.11
\\

\addlinespace[1pt]

FastVID~\cite{shen2026fastvid}\venue{NeurIPS'25}
& \qagnostic
&
& 44.22
& 68.26
& 80.89
& 66.56
& 57.33
& 61.56
& 74.43
& 75.52
& 64.80 & 95.90
\\

VidCom$^2$~\cite{liu2025video}\venue{EMNLP'25}
& \qagnostic
&
& \second{47.45}
& 70.59
& 80.89
& 70.44
& \best{60.44}
& \second{64.10}
& 76.54
& 73.92
& 66.52 & 98.45 
\\

VisionZip~\cite{yang2025visionzip}\venue{CVPR'25}
& \qagnostic
&
& \second{47.45}
& \second{71.04}
& \best{82.67}
& \second{70.67}
& 59.78
& \best{65.37}
& \second{76.68}
& \best{76.80}
& \underline{67.47} & \underline{99.85}
\\

SToP~\cite{kim2026sink}\venue{ECCV'26}
& \qagnostic
&
& 45.64
& 68.96
& 81.33
& 67.56
& 58.00
& 63.58
& 75.80
& 75.36
& 65.87 & 97.49 
\\

UniComp~\cite{yuan2026unicomp}\venue{CVPR'26}
& \qagnostic
&
& 47.13
& 70.07
& 80.67
& 69.33
& \second{60.22}
& 64.02
& \second{76.68}
& 73.44
& 66.27 & 98.08
\\

\rowcolor{OursBlue}
\textbf{\rere (Ours)}
& \qagnostic
&
& \best{49.45}
& \best{71.37}
& \second{82.11}
& \best{71.56}
& \best{60.44}
& \second{64.10}
& \best{76.95}
& \second{76.64}
& \textbf{67.70} & \textbf{100.20}      
\\

\midrule

DyCoke~\cite{tao2025dycoke}\venue{CVPR'25}
& \qaware
& \multirow{9}{*}{\textbf{25\%}}
& 46.61
& 68.48
& 79.33
& 67.78
& 58.33
& 59.09
& 74.01
& 73.44
& 64.33 & 95.20
\\

HoliTom~\cite{shao2026holitom}\venue{NeurIPS'25}
& \qaware
&
& 46.42
& 69.85
& 81.00
& 69.89
& 58.67
& 63.65
& 75.71
& 73.60
& 65.85 & 97.45
\\

EarlyTom~\cite{earlytom}\venue{CVPR'26}
& \qaware
&
& 45.32
& 68.70
& 80.00
& 67.44
& 58.67
& 61.93
& 74.29
& 73.76
& 64.80 & 95.91
\\

\addlinespace[1pt]

FastVID~\cite{shen2026fastvid}\venue{NeurIPS'25}
& \qagnostic
&
& 42.22
& 66.11
& 78.00
& 63.44
& 56.89
& 58.56
& 71.80
& 74.24
& 62.59 & 92.63
\\

VidCom$^2$~\cite{liu2025video}\venue{EMNLP'25}
& \qagnostic
&
& \second{46.48}
& 68.93
& 78.89
& 67.67
& \best{60.22}
& 62.23
& 74.56
& 72.16
& 64.87 & 96.01
\\

VisionZip~\cite{yang2025visionzip}\venue{CVPR'25}
& \qagnostic
&
& 45.26
& \second{70.15}
& \second{81.22}
& \best{69.78}
& 59.44
& \best{64.02}
& \second{75.53}
& \second{75.04}
& \underline{66.00} & \underline{97.68}
\\

SToP~\cite{kim2026sink}\venue{ECCV'26}
& \qagnostic
&
& 43.71
& 66.11
& 79.00
& 63.44
& 55.89
& 62.60
& 75.48
& 73.92
& 64.36 & 95.26
\\

UniComp~\cite{yuan2026unicomp}\venue{CVPR'26}
& \qagnostic
&
& 45.19
& 68.37
& 78.56
& \second{67.89}
& 58.67
& 63.28
& 75.21
& 73.44
& 65.10 & 96.35
\\

\rowcolor{OursBlue}
\textbf{\rere (Ours)}
& \qagnostic
&
& \best{48.55}
& \best{70.33}
& \best{81.56}
& \best{69.78}
& \second{59.67}
& \second{63.50}
& \best{76.13}
& \best{75.36}
& \textbf{66.77} & \textbf{98.83}  
\\
\midrule

DyCoke~\cite{tao2025dycoke}\venue{CVPR'25}
& \qaware
& \multirow{9}{*}{\textbf{10\%}}
& 43.96
& 67.15
& 77.11
& 66.11
& 58.22
& 55.27
& 69.69
& 72.80
& 61.77 & 91.43
\\

HoliTom~\cite{shao2026holitom}\venue{NeurIPS'25}
& \qaware
&
& 42.54
& 67.44
& 77.33
& 67.11
& 57.89
& 61.63
& 73.18
& 72.00
& 63.36 & 93.77
\\

EarlyTom~\cite{earlytom}\venue{CVPR'26}
& \qaware
&
& 41.96
& 64.96
& 75.22
& 63.56
& 56.11
& 59.84
& 71.44
& 71.84
& 62.01 & 91.77
\\

\addlinespace[1pt]

FastVID~\cite{shen2026fastvid}\venue{NeurIPS'25}
& \qagnostic
&
& 38.22
& 61.78
& 69.78
& 61.00
& 54.56
& 54.45
& 67.62
& 71.84
& 58.78 & 87.00 
\\

VidCom$^2$~\cite{liu2025video}\venue{EMNLP'25}
& \qagnostic
&
& 43.45
& 64.22
& 74.33
& 62.78
& 55.56
& 58.26
& 67.57
& 69.44
& 60.59 & 89.67 
\\

VisionZip~\cite{yang2025visionzip}\venue{CVPR'25}
& \qagnostic
&
& 41.51
& 66.11
& 75.67
& \second{65.89}
& 56.78
& 60.51
& 71.57
& 70.24
& 61.99 & 91.74 
\\

SToP~\cite{kim2026sink}\venue{ECCV'26}
& \qagnostic
&
& 40.80
& 62.30
& 73.56
& 59.33
& 54.00
& 60.21
& \second{73.41}
& 71.20
& 61.58 & 91.15
\\

UniComp~\cite{yuan2026unicomp}\venue{CVPR'26}
& \qagnostic
&
& \second{43.58}
& \second{66.89}
& \second{76.89}
& 65.78
& \second{58.00}
& \second{61.63}
& 72.72
& \second{72.96}
& \underline{63.56} & \underline{94.07}
\\

\rowcolor{OursBlue}
\textbf{\rere (Ours)}
& \qagnostic
&
& \best{45.19}
& \best{68.78}
& \best{79.89}
& \best{67.89}
& \best{58.56}
& \best{61.93}
& \best{74.01}
& \best{74.56}
& \textbf{64.89} & \textbf{96.05}  
\\

\bottomrule
\end{tabular}
\end{adjustbox}
\end{table*}

\subsection{Reinforced Token Selection}
\label{sec:reward_guided_selection}

We use the reward to train a lightweight selector
\(S_\theta\) that assigns a retention score to each visual token.
Given a retention budget, the selector retains the top-scoring tokens
to form a fixed-size subset.
Because the selected indices are discrete, gradients cannot be
backpropagated through the selection step.
We therefore model the selector as a stochastic policy and optimize it
with reinforcement learning.

The selector computes each retention score from the token's visual
content, temporal change, and local spatial context.
Temporal change is measured by the feature difference at the same
spatial position between consecutive frames.
Local spatial context is captured by feature differences between the
token and its neighbors in the same frame.
The selector concatenates these three signals and maps them to retention
scores
\(\mathbf{s}=S_\theta(X)=[s_{t,n}]_{(t,n)\in\mathcal{I}}
\in\mathbb{R}^{T\times N}\).
 

During training, we sample \(G\) rollouts from the selector policy to
explore different retained subsets.
For each rollout, we sample a token ranking without replacement using
Gumbel Top-\(K\): we add independent Gumbel noise to \(\mathbf{s}\)
and sort the perturbed scores in descending order.
For each budget \(\rho_j\in\mathcal{B}\), we retain
\(k_j=\lfloor\rho_jTN\rfloor\) tokens.
For the \(g\)-th rollout, the first \(k_j\) tokens in the ranking
\(\omega^{(g)}\) form the candidate subset \(\mathcal{K}_j^{(g)}\).
Because all budgets share the same ranking, their subsets are nested:
\(\mathcal{K}_1^{(g)}\subseteq\cdots\subseteq\mathcal{K}_m^{(g)}\).


The frozen reconstruction model assigns each candidate
\(\mathcal{K}_j^{(g)}\) a reward
\(r_j^{(g)}=R_\phi(\mathcal{K}_j^{(g)},
\mathcal{I}\setminus\mathcal{K}_j^{(g)})\).
Because different budgets leave different numbers of tokens to
reconstruct, reward values vary systematically across budgets.
We therefore compute a group-relative advantage for each candidate by
normalizing the \(G\) rollout rewards separately at each budget
\(\rho_j\), using their mean \(\mu_j\) and standard deviation
\(\sigma_j\):
\begin{equation}
\label{eq:group_relative_advantage}
A_j^{(g)}
=
\frac{r_j^{(g)}-\mu_j}
{\max\!\left(\sigma_j,\epsilon_A\right)}.
\end{equation}
Here, \(\epsilon_A>0\) bounds the denominator away from zero.


We use these advantages to optimize the selector policy, modeled as a
Plackett--Luce distribution~\cite{maystre2015fast} over token rankings induced by the selector
scores.
At step \(q\), the policy selects \(\omega_q^{(g)}\) from the remaining
tokens with probability
\begin{equation}
\label{eq:plackett_luce_policy}
\pi_\theta\!\left(
\omega_q^{(g)}
\mid
\omega_{<q}^{(g)},X
\right)
=
\frac{
\exp\!\left(s_{\omega_q^{(g)}}\right)
}{
\sum\nolimits_{i\in\mathcal{I}\setminus\omega_{<q}^{(g)}}
\exp(s_i)
},
\end{equation}
where \(\omega_{<q}^{(g)}\) denotes the tokens selected before step
\(q\).
For budget \(\rho_j\), the log-probability of the ordered prefix
forming \(\mathcal{K}_j^{(g)}\) is
\(\ell_j^{(g)}=\sum_{q=1}^{k_j}\log
\pi_\theta(\omega_q^{(g)}\mid\omega_{<q}^{(g)},X)\).
A token choice may be shared across budgets; we therefore aggregate the
advantages of all subsets containing the choice at position \(q\):
\(\widetilde{A}_q^{(g)}=\sum_{j:\,q\leq k_j}A_j^{(g)}\).
The resulting policy-gradient objective is
\begin{equation}
\label{eq:selector_objective}
\begin{aligned}
\mathcal{L}_{\mathrm{sel}}
&=
-\frac{1}{mG}
\sum\nolimits_{g=1}^{G}
\sum\nolimits_{j=1}^{m}
A_j^{(g)}\ell_j^{(g)}
\\
&=
-\frac{1}{mG}
\sum\nolimits_{g=1}^{G}
\sum\nolimits_{q=1}^{k_m}
\widetilde{A}_q^{(g)}
\log
\pi_\theta\!\left(
\omega_q^{(g)}
\mid
\omega_{<q}^{(g)},X
\right).
\end{aligned}
\end{equation}
We minimize \(\mathcal{L}_{\mathrm{sel}}\) to update the selector
parameters \(\theta\).
The objective encourages choices with positive aggregated advantages
and discourages those with negative ones.

\subsection{Inference}
\label{sec:inference}

At inference, the trained selector chooses visual tokens without the
reconstruction model or rollout sampling.
It computes scores for all visual tokens in a single parallel forward
pass.
For each budget \(\rho_j\), the retained set is
\(\mathcal{K}_j=\operatorname{TopK}(\mathbf{s},k_j)\).
Sharing the same ranking across budgets ensures nested retained sets:
\(\mathcal{K}_1\subseteq\cdots\subseteq\mathcal{K}_m\).
We pass the retained features \(X_{\mathcal{K}_j}\) and coordinates
\(P_{\mathcal{K}_j}\) to the LLM in their original spatiotemporal order.

\begin{table}[t]
\centering
\caption{
Results on the lightweight Qwen3.5-0.8B.
\rere approaches Vanilla at 10\% and exceeds it at 25\% and 40\% retention on average.
}
\label{tab:query_agnostic_comparison_qwen3d5}

\small
\setlength{\tabcolsep}{2.6pt}
\renewcommand{\arraystretch}{1.08}

\begin{adjustbox}{max width=\columnwidth,center}
\begin{tabular}{@{}lccccccc@{}}
\toprule
\textbf{Method} &
\textbf{Budget} &
\textbf{LVBench} &
\textbf{VidMME} &
\textbf{LVB} &
\textbf{MLVU} &
\textbf{MMVU} &
\textbf{Avg.}
\\
\midrule

\rowcolor{VanillaGray}
Vanilla
& \textbf{100\%}
& 42.16
& 53.96
& 52.43
& 58.69
& 43.52
& 50.15
\\
\midrule


VidCom$^2$
& \multirow{5}{*}{\textbf{10\%}}
& \textbf{39.96}
& \underline{51.89}
& \underline{50.79}
& 56.85
& 42.72
& \underline{48.44}
\\

VisionZip
&
& 35.96
& 47.30
& 50.11
& 54.83
& 41.44
& 45.93
\\

SToP
&
& 34.22
& 42.81
& 50.11
& 54.14
& 39.84
& 44.22
\\

UniComp
&
& 37.38
& 49.74
& \underline{50.79}
& \underline{57.27}
& \textbf{46.08}
& 48.25
\\

\rowcolor{OursBlue}
\textbf{\rere (Ours)}
&
& \underline{38.86}
& \textbf{52.22}
& \textbf{52.80}
& \textbf{57.82}
& \underline{45.12}
& \textbf{49.36}
\\
\midrule


VidCom$^2$
& \multirow{5}{*}{\textbf{25\%}}
& 40.61
& \textbf{54.19}
& 51.83
& 58.46
& 42.88
& 49.59
\\

VisionZip
&
& 40.61
& 52.70
& 51.61
& 58.69
& 44.32
& 49.59
\\

SToP
&
& 36.86
& 46.26
& 50.79
& 57.27
& 41.28
& 46.49
\\

UniComp
&
& \textbf{40.93}
& 52.00
& \underline{52.43}
& \underline{59.29}
& \textbf{46.08}
& \underline{50.15}
\\

\rowcolor{OursBlue}
\textbf{\rere (Ours)}
&
& \underline{40.74}
& \underline{53.44}
& \textbf{53.25}
& \textbf{59.61}
& \underline{44.96}
& \textbf{50.40}
\\
\midrule


VidCom$^2$
& \multirow{5}{*}{\textbf{40\%}}
& \underline{41.70}
& \underline{53.93}
& 52.36
& 58.42
& 42.56
& 49.79
\\

VisionZip
&
& \textbf{41.83}
& 53.15
& 52.13
& \underline{59.38}
& 43.84
& 50.07
\\

SToP
&
& 38.67
& 49.70
& 52.13
& 58.60
& 42.24
& 48.27
\\

UniComp
&
& 40.80
& 53.33
& \underline{53.25}
& 59.25
& \textbf{46.72}
& \textbf{50.67}
\\

\rowcolor{OursBlue}
\textbf{\rere (Ours)}
&
& 41.64
& \textbf{54.48}
& \textbf{53.33}
& \textbf{59.43}
& \underline{44.32}
& \underline{50.64}
\\
\bottomrule
\end{tabular}
\end{adjustbox}
\end{table}

\section{Experiments}

\subsection{Experimental Setup}

\noindent\textbf{Models and Benchmarks.}
We conduct our main experiments on Qwen3.5~\cite{qwen3.5}, a recent family of
hybrid-attention MLLMs, across multiple model scales.
We also evaluate on earlier MLLMs, Qwen2.5-VL~\cite{qwen2.5,bai2025qwen25vltechnicalreport}.
To evaluate transfer across model sizes, we apply the selector trained
on Qwen3.5-0.8B to Qwen3.5-35B-A3B without further
training.
We evaluate on LVBench~\cite{wang2025lvbench}, Video-MME (w/o subtitles)~\cite{fu2025video}, LongVideoBench~\cite{wu2024longvideobench} (i.e., LVB),
MMVU~\cite{zhao2025mmvu}, and MLVU~\cite{zhou2025mlvu}, covering diverse video lengths and temporal
understanding tasks.

\noindent\textbf{Baselines.} 
On Qwen3.5, we compare \rere with five query-agnostic methods
(VidCom2~\cite{liu2025video}, VisionZip~\cite{yang2025visionzip}, UniComp~\cite{yuan2026unicomp}, FastVID~\cite{shen2026fastvid}, and SToP~\cite{kim2026sink}) and three query-aware
methods (HoliTom~\cite{shao2026holitom}, EarlyTom~\cite{earlytom}, and DyCoke~\cite{tao2025dycoke}).
Due to space constraints, we report all baselines for Qwen3.5-9B and
only the most competitive ones in other tables; full results and
implementation details are provided in the supplementary appendix for
reproducibility.


\noindent\textbf{Training and Evaluation.}
We train the reconstruction model on Kinetics-400~\cite{kay2017kinetics} and 
LLaVA-Video-178K~\cite{zhang2024llava}; and train
the selector
on LLaVA-Video-178K~\cite{zhang2024llava}, using only video content without task labels or text annotations.
The visual encoder and LLM remain frozen during training.
Reconstruction model training takes 12 hours on 16 GPUs, while selector training takes 2.5 hours on 8 GPUs.
For Qwen3.5-9B, \rere uses a 1.71M-parameter selector and a 10.51M-parameter visual reconstruction model. Only the selector is used at inference, keeping \rere lightweight and fast.
For each backbone, we compare methods under matched visual token budgets
and the same evaluation settings and hardware.
Due to space constraints, additional training hyperparameters,
evaluation settings and so on are provided in the appendix of the supplementary
material.

\subsection{Main Results}

\newcommand{\NA}{-}

\begin{table}[t]
\centering
\caption{
Results on the Qwen2.5-VL, where \rere matches or exceeds baselines and shows compatibility with earlier MLLMs.
}
\label{tab:query_agnostic_comparison_qwen2d5}

\small
\setlength{\tabcolsep}{2.6pt}
\renewcommand{\arraystretch}{1.08}

\begin{adjustbox}{max width=\columnwidth,center}
\begin{tabular}{@{}lccccccc@{}}
\toprule
\textbf{Method} &
\textbf{Budget} &
\textbf{LVBench} &
\textbf{VidMME} &
\textbf{LVB} &
\textbf{MLVU} &
\textbf{MMVU} &
\textbf{Avg.}
\\
\midrule

\rowcolor{VanillaGray}
Vanilla
& \textbf{100\%}
& 41.19
& 63.88
& 59.54
& 68.20
& 66.40
& 59.84
\\
\midrule


VidCom$^2$
& \multirow{5}{*}{\textbf{10\%}}
& \underline{39.51}
& 61.37
& 54.90
& 61.69
& 62.56
& 56.01
\\

VisionZip
&
& 38.48
& \textbf{61.56}
& 56.55
& 63.66
& 62.40
& 56.53
\\

SToP
&
& 36.09
& 56.81
& \underline{58.27}
& 63.36
& 58.24
& 54.55
\\

UniComp
&
& \textbf{39.77}
& \underline{61.52}
& 56.84
& 63.61
& \textbf{65.12}
& \textbf{57.37}
\\

\rowcolor{OursBlue}
\textbf{\rere (Ours)}
&
& 38.22
& 60.56
& \textbf{58.64}
& \underline{64.42}
& \underline{64.64}
& \underline{57.30}
\\
\midrule


VidCom$^2$
& \multirow{5}{*}{\textbf{25\%}}
& \textbf{42.22}
& \textbf{64.70}
& 58.56
& 67.07
& 64.64
& \underline{59.44}
\\

VisionZip
&
& 41.45
& 64.26
& 58.56
& 66.78
& 64.96
& 59.20
\\

SToP
&
& 38.41
& 59.96
& \textbf{60.21}
& 66.94
& 61.44
& 57.39
\\

UniComp
&
& \underline{41.77}
& \textbf{64.70}
& 58.49
& \underline{67.26}
& 64.48
& 59.34
\\

\rowcolor{OursBlue}
\textbf{\rere (Ours)}
&
& 41.12
& \underline{64.37}
& \underline{59.54}
& \textbf{68.40}
& \textbf{67.68}
& \textbf{60.22}
\\
\midrule


VidCom$^2$
& \multirow{5}{*}{\textbf{40\%}}
& 41.64
& \textbf{66.04}
& 60.06
& 68.49
& 65.28
& \underline{60.30}
\\

VisionZip
&
& 41.90
& 65.81
& 59.54
& 68.38
& 65.28
& 60.18
\\

SToP
&
& 38.93
& 61.70
& 59.91
& \underline{68.50}
& 62.88
& 58.38
\\

UniComp
&
& \underline{42.03}
& 65.00
& \textbf{60.58}
& 67.96
& \underline{65.76}
& 60.27
\\

\rowcolor{OursBlue}
\textbf{\rere (Ours)}
&
& \textbf{42.09}
& \underline{66.00}
& \underline{60.36}
& \textbf{69.66}
& \textbf{66.88}
& \textbf{61.00}
\\
\bottomrule
\end{tabular}
\end{adjustbox}
\end{table}

\textbf{Results on Qwen3.5-9B.} As shown in Table 1, \rere achieves the highest average accuracy across all three token budgets on Qwen3.5-9B. 
At a 40\% retention budget, it discards 60\% of visual tokens yet reaches an average score of 67.70, surpassing the uncompressed Vanilla score of 67.57 with 100.20\% accuracy retention.
The gains are especially clear on the long-video benchmark LVBench, where \rere scores 49.45 at 40\% retention and 48.55 at 25\% retention. 
Both results exceed the uncompressed baseline of 48.03 and outperform the second-best methods by 2.00 and 1.94 points, respectively. 
Across all benchmarks at 25\% retention, \rere attains an average score of 66.77 and preserves 98.83\% of full-model performance. 
Even under an aggressive 10\% token budget, \rere reaches an average score of 64.89 and preserves 96.05\% of the full-model accuracy. 
At this high pruning ratio, it ranks first across all five benchmarks and outperforms the second-best method, UniComp, by 1.33 points on average.


Furthermore, we also observe that heuristic baselines suffer accuracy drops on specific benchmarks despite competitive overall results. 
For example, at a 10\% budget, FastVID trails Vanilla by 9.81 points on LVBench and 10.47 points on LongVideoBench.
Similarly, STOP falls from 71.33 to 59.33 on the Medium subset of VideoMME, and VidCom² drops from 77.64 to 67.57 on MLVU. 
These benchmark-specific drops indicate that hand-crafted criteria, such as similarity, attention, or local density, do not always align with diverse task demands. 
On Qwen3.5, HoliTom and DyCoke can apply their attention-based intra-LLM operations only in the full-attention layers, which may explain their weaker results.
In contrast, Re2Re operates before the LLM, and explicitly supervises semantics preservation through reconstruction rewards, maintaining stable accuracy across benchmarks and budgets.

\begin{table}[t]
    \centering
    \caption{
        Ablation study of \rere components, showing that the multi-branch architecture, masking strategy, and reconstruction reward each contribute to the final performance. For the component being ablated, ``w/ X'' means that only X is used.
    }
    \label{tab:ablation_study}

    \begingroup
    \small
    \setlength{\tabcolsep}{4.2pt}
    \renewcommand{\arraystretch}{1.10}

    \begin{adjustbox}{max width=\columnwidth,center}
    \begin{tabular}{@{}lcccc@{}}
        \toprule
        \multirow{2}{*}{\textbf{Ablation Variant}}
        & \multicolumn{2}{c}{\textbf{LVBench}}
        & \multicolumn{2}{c}{\textbf{VideoMME}} \\
        \cmidrule(lr){2-3}
        \cmidrule(lr){4-5}
        & \textbf{10\%}
        & \textbf{40\%}
        & \textbf{10\%}
        & \textbf{40\%} \\
        \midrule

        \rowcolor{OursBlue}
        \textbf{Full Model}
        & 45.19 & 49.45 & 68.78 & 71.37 \\ 

        \midrule


        w/ Temporal-Branch
        & 44.67 & 48.87 & 68.44 & 70.81 \\

        w/ Spatial-Branch
        & 43.71 & 48.42 & 68.26 & 70.56 \\

        w/ Content-Branch
        & 43.38 & 47.42 & 68.33 & 70.33 \\ \midrule

        w/ Random Mask
        & 44.87 & 47.97 & 67.93 & 70.52 \\

        w/ Spatial/Temp/Frame Mask
        & 44.09 & 47.90 & 66.11 & 68.26 \\ \midrule

        Recon. $\rightarrow$ Coverage Reward
        & 43.32 & 43.83 & 64.11 & 66.03 \\

        \bottomrule
    \end{tabular}
    \end{adjustbox}

    \endgroup
\end{table}

\noindent\textbf{Results on Qwen3.5-0.8B.} We further evaluate \rere on the compact Qwen3.5-0.8B model in Table~\ref{tab:query_agnostic_comparison_qwen3d5}, where it achieves the best or near-best average accuracy across all three token budgets. 
At 25\% and 40\% budgets, \rere attains average scores of 50.40 and 50.64, surpassing the uncompressed Vanilla baseline of 50.15. 
Even at a 10\% budget, it outperforms the full model on LongVideoBench at 52.80 versus 52.43 and on MMVU at 45.12 versus 43.52. 
These gains suggest that removing redundant tokens reduces distraction for the 0.8B model.
In contrast, heuristic methods such as VisionZip and SToP drop from 53.96 to 47.30 and 42.81 on VideoMME at a 10\% budget.

\noindent\textbf{Results on Qwen2.5-VL-7B.} To verify compatibility with earlier MLLM architectures, we evaluate \rere on Qwen2.5-VL in Table~\ref{tab:query_agnostic_comparison_qwen2d5}. 
\rere achieves the highest average accuracy across at 25\% and 40\% token budgets. 
At 40\% retention, it reaches an average score of 61.00 and surpasses the uncompressed Vanilla baseline of 59.84 across all five benchmarks, with clear gains on VideoMME at 66.00 versus 63.88 and MLVU at 69.66 versus 68.20. 
At 25\% retention, it also exceeds the full model on average at 60.22 versus 59.84 and ranks first on both MLVU and MMVU. 
Even at a 10\% budget, \rere leads on LVB and MLVU while preserving 95.75\% of the full-model accuracy.


\begin{table}[t]
    \centering
    \caption{
        Plug-and-play cross-model transfer results on Qwen3.5-35B-A3B, where the selector trained on Qwen3.5-0.8B is directly applied and matches or exceeds baselines.
    }
    \label{tab:qwen35_transfer}

    \begingroup
    \small
    \setlength{\tabcolsep}{2.8pt}
    \renewcommand{\arraystretch}{1.10}

    \begin{adjustbox}{max width=\columnwidth,center}
    \begin{tabular}{@{}lcccccc@{}}
        \toprule
        \multirow{2}{*}{\textbf{Method}}
        & \multicolumn{2}{c}{\textbf{VideoMME}}
        & \multicolumn{2}{c}{\textbf{LVB}}
        & \multicolumn{2}{c}{\textbf{MMVU}} \\
        \cmidrule(lr){2-3}
        \cmidrule(lr){4-5}
        \cmidrule(lr){6-7}
        & \textbf{10\%} & \textbf{40\%}
        & \textbf{10\%} & \textbf{40\%}
        & \textbf{10\%} & \textbf{40\%} \\
        \midrule

        \rowcolor{VanillaGray}
        Vanilla (100\%)
        & \multicolumn{2}{c}{74.26}
        & \multicolumn{2}{c}{67.31}
        & \multicolumn{2}{c}{78.56} \\

        \midrule

        DyCoke
        & \underline{71.74}
        & 73.93
        & 62.38
        & 65.89
        & 75.52
        & 77.12 \\

        SToP
        & 66.44
        & 72.78
        & \textbf{65.07}
        & \underline{67.24}
        & 72.48
        & 77.92 \\

        VidCom$^{2}$
        & 68.70
        & \textbf{74.48}
        & 59.99
        & 66.49
        & 73.44
        & \underline{78.56} \\

        VisionZip
        & 67.56
        & \underline{74.41}
        & 63.20
        & 66.72
        & 70.08
        & 77.92 \\

        UniComp
        & 70.59
        & 74.15
        & 63.80
        & 66.49
        & \underline{76.96}
        & 77.28 \\

        \midrule

        \rowcolor{OursBlue}
        \textbf{\rere (Ours)}
        & \textbf{71.93}
        & 74.33
        & \underline{64.85}
        & \textbf{67.54}
        & \textbf{77.28}
        & \textbf{78.72} \\

        \bottomrule
    \end{tabular}
    \end{adjustbox}

    \endgroup
\end{table}

\subsection{Ablation Study}
We conduct ablation studies on LVBench and VideoMME in Table~\ref{tab:ablation_study}. 
First, using any contextual cue alone in the selector, such as temporal, spatial, or content features, reduces accuracy across both budgets.
Second, training the reconstructor with only random masking or structured spatial, tube, and frame masking underperforms our mixed masking strategy, showing that diverse masking patterns improve downstream QA accuracy. 
Finally, we replace the reconstruction reward model with a rule-based coverage reward, which matches each discarded token to its nearest retained token in feature space and uses their average similarity as the reward. 
This variant causes the largest drop, reducing LVBench accuracy from 49.45 to 43.83 and VideoMME accuracy from 71.37 to 66.03 at a 40\% budget. 
These results suggest that our learned reconstruction reward provides more effective supervision for token selection than the similarity-based coverage reward.

 \begin{figure*}[t]
      \centering
      \includegraphics[width=\textwidth]{
          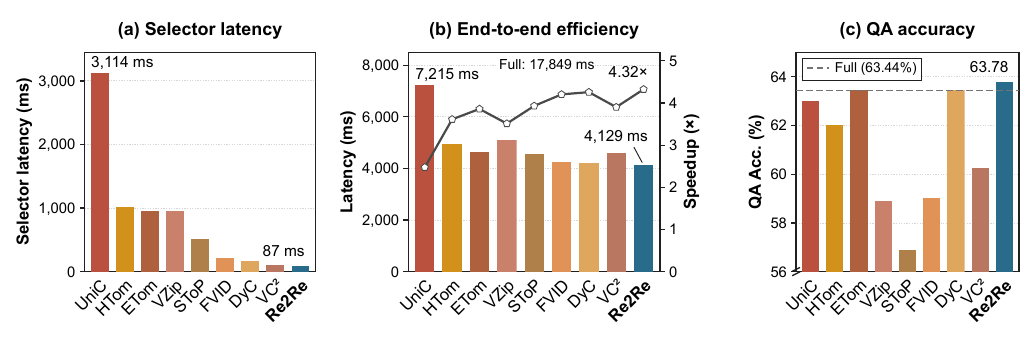
      }
      \caption{Efficiency and accuracy comparison on VideoMME-Long at 256K context and 2,048 frames under a 10\% token budget, where \rere achieves the lowest selector latency of 87 ms and 4.32x end-to-end speedup over the full model, while outperforming it in accuracy.}
      \label{fig:effi}
  \end{figure*}

 \begin{figure}[t]
      \centering
      \includegraphics[width=\linewidth]{
          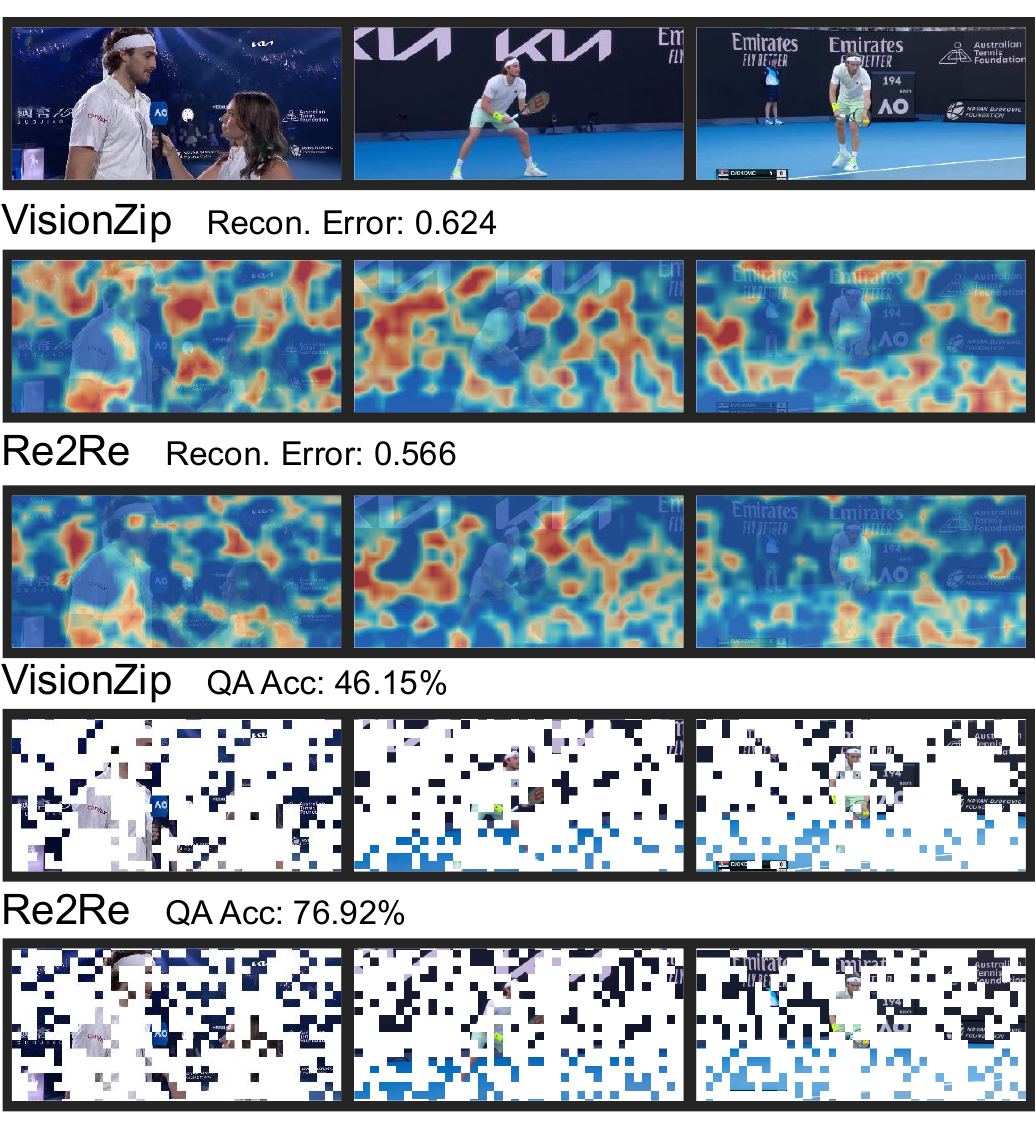
      }
      \caption{Case study comparing VisionZip and \rere, where lower reconstruction error yields better retention of critical visual tokens and leads to higher QA accuracy.}
      \label{fig:re2re_cases}
  \end{figure}

\subsection{Zero-Shot Cross-Scale Transfer}
We apply the selector trained on Qwen3.5-0.8B to the larger Qwen3.5-35B-A3B model in Table~\ref{tab:qwen35_transfer} by transferring its token-selection masks.
This plug-and-play evaluation shows that \rere maintains strong performance across scales without retraining. 
At a 40\% budget, \rere reaches 78.72 on MMVU, exceeding the uncompressed Vanilla baseline of 78.56. 
It also achieves 67.54 on LVB, ranking first among all methods. 
Even at an aggressive 10\% budget, \rere outperforms all heuristic baselines on MMVU with a score of 77.28. 
These results demonstrate that the selector captures generalizable visual token importance, enabling zero-shot transfer across model scales.

\subsection{Long Video Efficiency and Accuracy}
We conduct experiments on VideoMME-Long by sampling videos at 1 FPS up to 2048 frames and comparing methods under a 10\% token budget using Qwen3.5-9B in Figure~\ref{fig:effi}.
\rere achieves a QA accuracy of 63.78\%, exceeding the uncompressed Full baseline of 63.44\%. 
In contrast, heuristic baselines such as SToP and FastVID suffer from severe accuracy drops down to 56.90\% and 58.98\%. 
For efficiency, \rere reduces the end-to-end latency from 17,849 ms to 4,129 ms, yielding a 4.32× speedup. 
While UniComp achieves competitive results in Tab.~\ref{tab:main_comparison}, it incurs an excessive selector latency of 3,113.6 ms and an end-to-end latency of 7,215.3 ms (2.47× speedup), whereas \rere introduces a minimal overhead of only 87 ms. 
These results demonstrate that \rere removes redundant visual tokens without sacrificing semantic fidelity, achieving a trade-off between accuracy and efficiency.

\subsection{Case Study}
Figure~\ref{fig:re2re_cases} compares \rere and VisionZip on a tennis video with 25\% of the tokens retained, or 14,080 out of 56,320 tokens. 
Across three key frames showing the entrance, a return during the match, and a later court scene, \rere achieves an overall reconstruction error of 0.566, compared with 0.624 for VisionZip. 
The error heatmaps show smaller reconstruction errors around the players and key action regions, consistent with the token retention patterns shown in the masks. 
For video QA tasks, \rere correctly answers 10 of 13 questions, reaching an accuracy of 76.92\%, while VisionZip answers 6 correctly, reaching 46.15\%. These results show that pruning with lower reconstruction error yields stronger QA performance.

\section{Conclusion}
We introduce \rere, a framework for visual token compression in long-video understanding. 
By freezing a masked feature reconstructor to score how accurately discarded tokens are recovered from retained subsets, \rere transforms reconstruction error into a direct semantics-preserving reward to optimize a lightweight, query-agnostic selector via RL. 
Across the hybrid-attention Qwen3.5 family and Qwen2.5-VL on five long-video benchmarks, \rere preserves or exceeds uncompressed accuracy while delivering a 4.32$\times$ end-to-end speedup with an 87 ms overhead, and supports zero-shot selector transfer across model scales without retraining.


\section*{LLM Usage Statement}
OpenAI ChatGPT provided reviewer-style feedback on the manuscript and helped refine author-produced text, code, experimental implementations, figures, diagrams, and other visual materials. Qwen3.8-27B generated captions for videos from Kinetics-400 and LLaVA-Video-178K to train the caption-reward selector (Appendix C.3). Re2Re itself was trained without captions or task labels. The authors conducted the literature review, formulated the research hypotheses, claims, and conclusions, and take full responsibility for all submitted content.
{
    \small

    \bibliographystyle{ieeenat_fullname}
    \bibliography{main}
}

\clearpage
\appendix



\newcommand{\SuppTOCPage}[1]{%
  \nobreak\hspace{0.4em}%
  \nobreak
  {\color{black!35}%
    \leaders\hbox to 0.5em{\hss.\hss}\hfill
  }%
  \nobreak\hspace{0.4em}%
  \nobreak
  \makebox[1.5em][r]{%
    \hyperref[#1]{\textcolor{black}{\pageref*{#1}}}%
  }%
}

\newcommand{\SuppEntry}[2]{%
  \par\addvspace{4pt}%
  \begingroup
    \hangindent=1.6em\relax
    \hangafter=1\relax
    \noindent
    \hyperref[#1]{\textcolor{black}{%
      \makebox[1.6em][l]{\textbf{\ref*{#1}}}%
      \textbf{#2}%
    }}%
    \nobreak\hspace{0.5em}%
    \nobreak\hfill
    \nobreak
    \makebox[1.5em][r]{%
      \hyperref[#1]{%
        \textcolor{black}{\textbf{\pageref*{#1}}}%
      }%
    }%
    \par
  \endgroup
}

\newcommand{\SuppSubEntry}[2]{%
  \par
  \begingroup
    \hangindent=3.8em\relax
    \hangafter=1\relax
    \noindent
    \hspace*{1.6em}%
    \hyperref[#1]{\textcolor{black}{%
      \makebox[2.2em][l]{\ref*{#1}}%
      #2%
    }}%
    \SuppTOCPage{#1}%
    \par
  \endgroup
}


\newpage
\twocolumn[{%
  {%
    \centering
    \Large
    \textbf{\thetitle}\\
    \vspace{0.5em}Supplementary Material\\
    \vspace{1.0em}
    \par
  }%

  \noindent\makebox[\textwidth][c]{%
    \begin{minipage}[t]{0.75\textwidth}
      \normalsize
      \setlength{\parindent}{0pt}
      \setlength{\parskip}{0pt}

      {\large\bfseries Contents\par}
      \smallskip

      \SuppEntry{app:implementation}
        {Implementation Details}
      \SuppSubEntry{app:implementation-reconstruction}
        {Visual Reconstruction Model}
      \SuppSubEntry{app:implementation-selector}
        {Visual Token Selector}
      \SuppSubEntry{app:implementation-baselines}
        {Baseline Selection and Reproduction}
      \SuppSubEntry{app:implementation-training}
        {Training Setup}
      \SuppSubEntry{app:implementation-evaluation}
        {Evaluation Setup}

      \SuppEntry{app:results}
        {Extended Experimental Evaluation}
      \SuppSubEntry{app:results-llava}
        {Cross-Architecture Evaluation on LLaVA}
      \SuppSubEntry{app:results-baselines}
        {Additional Baseline Comparisons}
      \SuppSubEntry{app:results-frames}
        {Evaluation Across Frame Counts}

      \SuppEntry{app:reward}
        {Reconstruction Reward Analysis}
      \SuppSubEntry{app:reward-ranking}
        {Ranking and Discrimination}
      \SuppSubEntry{app:reward-approximation}
        {Learned Reconstruction vs.\ Heuristic Approximation}
      \SuppSubEntry{app:reward-alternative}
        {Alternative Reward Signals}

      \SuppEntry{app:transfer}
        {Cross-Scale Transfer}

      \SuppEntry{app:efficiency}
        {Efficiency Analysis}
      \SuppSubEntry{app:efficiency-measurement}
        {Efficiency Measurement}
      \SuppSubEntry{app:efficiency-latency}
        {Latency Breakdown}
      \SuppSubEntry{app:efficiency-budgets}
        {Efficiency Across Retention Budgets}

      \SuppEntry{app:statistical_significance}
      {Statistical Significance of Accuracy Gains}
      \SuppEntry{app:qualitative}
        {Qualitative Analysis and Prompts}
        \SuppSubEntry{app:qualitative_results}{Qualitative Results}
        \SuppSubEntry{app:prompts}{Evaluation Prompts}
      \SuppEntry{limitations}{Limitations}

    \end{minipage}%
  }\par
  \vspace{20pt}
}]



\section{Implementation Details}
\label{app:implementation}
\subsection{Visual Reconstruction Model}
\label{app:implementation-reconstruction}
\noindent\textbf{Decoder Architecture and Position Encoding.}
The reconstruction decoder consists of three cross-attention blocks with a hidden dimension of 512 and eight attention heads. 
We project the retained visual features to the decoder dimension to form the memory. 
Each omitted position is represented by a shared learnable mask embedding. We use fixed three-dimensional sinusoidal position embeddings, with 128, 192, and 192 dimensions assigned to the temporal, height, and width coordinates, respectively. 
We add the position embeddings to both the memory and the queries. Each block updates the queries through cross-attention to the retained memory, followed by a feed-forward network with a hidden dimension of 2,048 and GELU activation. 
A final linear projection maps the queries back to the visual feature space.
 
\noindent\textbf{Feature Normalization.}
We normalize each visual token across its feature channels using LayerNorm~\cite{ba2016layer} without learnable affine parameters.
We then standardize each channel using its mean and standard deviation estimated from the training set.
We set the LayerNorm epsilon to \(10^{-5}\) and the minimum standard deviation to \(10^{-3}\).
The same fixed normalization is applied to the retained decoder inputs and the omitted reconstruction targets.
 
\noindent\textbf{Mask Sampling.}  We sample one mask for each training clip.
The probabilities of selecting random, spatial block, temporal tube, and temporal block masks are 40\%, 25\%, 25\%, and 10\%, respectively.
We independently select a masking ratio range of 30--60\%, 60--80\%, or 80--90\% with probabilities of 30\%, 50\%, and 20\%.
We then sample the masking ratio uniformly within the selected range.

\subsection{Visual Token Selector}
\label{app:implementation-selector}
\noindent\textbf{Selector Architecture.}
The selector first reduces each 4,096-dimensional visual token to 1,024 dimensions by averaging consecutive groups of four channels.
It then constructs three features for each token.
The content feature is the reduced token itself.
The temporal feature is the difference between the current token and the token at the same spatial position in the previous frame.
For the first frame, we use the current token as its temporal feature.
We concatenate the content, temporal, and spatial features with indicators of valid neighbors.
The resulting feature passes through a 512-dimensional hidden layer with GELU and a linear layer to produce a scalar retention score.

\subsection{Baseline Selection and Reproduction}
 \label{app:implementation-baselines}
\noindent\textbf{Baseline Methods.}
We compare \rere with eight visual token compression methods: VidCom2~\cite{liu2025video}, VisionZip~\cite{yang2025visionzip}, UniComp~\cite{yuan2026unicomp}, FastVID~\cite{shen2026fastvid}, HoliTom~\cite{shao2026holitom}, DyCoke~\cite{tao2025dycoke}, EarlyTom~\cite{earlytom}, and SToP~\cite{kim2026sink}.
VidCom2 scores tokens using their similarities to video-level and frame-level features and dynamically allocates the token budget across frames.
VisionZip retains dominant tokens according to visual attention and merges the remaining tokens into contextual representatives.  UniComp combines temporal frame grouping, adaptive token allocation, and spatial compression based on feature uniqueness.
FastVID segments videos temporally and selects salient and contextual tokens using attention and feature density.
HoliTom combines temporal segmentation and token merging before the LLM with an additional merging operation inside the LLM.
DyCoke combines temporal token compression with dynamic KV cache pruning during generation.  EarlyTom compresses tokens in the vision encoder and further merges tokens inside the LLM.
SToP adjusts spatial and temporal pruning to reduce the retention of sink tokens.
 
\noindent\textbf{Retention Budgets.}
We evaluate all methods at target retention budgets of 10\%, 25\%, and 40\%.
The budget is defined as the number of visual tokens entering the LLM relative to the number before compression.
For methods that introduce contextual or merged tokens, these tokens are included in the retained-token count.
We align the token allocation of UniComp, FastVID, and DyCoke with the target budgets while retaining their original scoring and compression operations.
For methods with frame-level grouping or integer allocation, the actual retention ratio follows their grouping and rounding rules.
 
\noindent\textbf{Model Adaptation.}
We use the released baseline implementations and adapt their visual token processing to each evaluated model.
For Qwen3.5, VisionZip selects dominant tokens and merges contextual tokens independently within each temporal slice.  We preserve the additional LLM token merging in HoliTom and EarlyTom and map their merging locations to the corresponding model layers.
For DyCoke, we apply dynamic KV cache pruning at the full-attention layers of Qwen3.5 and set the dynamic pruning ratio to 0.8.
For Qwen2.5-VL, we use the released model-specific implementations where available and adapt the remaining methods to its visual token grid and language model.
For LLaVA-Video, compression operates on visual content tokens, while the learned row-separator tokens are retained.

\subsection{Training Setup} 
\label{app:implementation-training}
\noindent\textbf{Visual Reconstruction Model.}
We train the reconstruction decoder on Kinetics-400~\cite{kay2017kinetics} and LLaVA-Video-178K~\cite{zhang2024llava} using visual features from a frozen Qwen3.5 encoder.
Videos are sampled at 2 FPS, with 2, 4, 8, or 16 input frames per training clip.
We train the decoder for 15 epochs with a global batch size of 256.
We use AdamW~\cite{loshchilov2019decoupledweightdecayregularization} with a learning rate of \(1\times10^{-4}\), betas of \((0.9, 0.95)\), and a weight decay of 0.05.
The learning rate follows a cosine schedule with a warmup over the first 5\% of training.
We clip the gradient norm at 1.0 and use BF16 precision.
 
\noindent\textbf{Visual Token Selector.}
We train the selector on LLaVA-Video-178K~\cite{zhang2024llava} with videos sampled at 2 FPS and up to 32 input frames.
The selector operates on visual features from the frozen Qwen3.5 ViT encoder.
We freeze the Qwen3.5 encoder and the reconstruction decoder to compute feature reconstruction rewards at the corresponding token positions.  
We jointly train the selector with retention budgets
$\mathcal{B}=\{0.10, 0.25, 0.40\}$.
For each training video, we sample $G=16$ rollout rankings.
Each ranking is generated by adding i.i.d.\ standard Gumbel noise
$g_i \sim \operatorname{Gumbel}(0,1)$ to the selector scores and
sorting $s_i + g_i$, corresponding to a Gumbel temperature of $1$.
We set $\epsilon=10^{-6}$ in Eq.~\ref{eq:reconstruction_reward} and
$\epsilon_A=10^{-6}$ in Eq.~\ref{eq:group_relative_advantage}.
The reconstruction rewards, their group means $\mu_j$, and standard
deviations $\sigma_j$ are computed in FP32 for numerical stability.
For each video and retention budget, we compute the group statistics over its $G$ rollouts.
We train the selector for one epoch with a global batch size of 256.
We use AdamW with a learning rate of \(1\times10^{-4}\), betas of \((0.9, 0.999)\), and no weight decay.
The learning rate is warmed up for 96 steps and then decayed to \(1\times10^{-6}\) with a cosine schedule.
We clip the gradient norm at 1.0.

\subsection{Evaluation Setup}
\label{app:implementation-evaluation}
\noindent\textbf{Main Evaluation.}  We evaluate \rere on LVBench~\cite{wang2025lvbench}, Video-MME~\cite{fu2025video}, LongVideoBench~\cite{wu2024longvideobench}, MMVU~\cite{zhao2025mmvu}, and MLVU~\cite{zhou2025mlvu}.
For Qwen3.5~\cite{qwen3.5}, we sample up to 128 frames per video and set the maximum number of pixels per frame to 921,600.
For Qwen2.5-VL~\cite{bai2025qwen25vltechnicalreport}, we sample videos at 2 FPS with a maximum of 128 frames and 401,408 pixels per frame.
For LLaVA-Video~\cite{zhang2024llava}, we use up to 64 frames and resize each frame to \(384\times384\) pixels.
 
\noindent\textbf{Long-Video Evaluation.}
We further evaluate Qwen3.5-9B on long videos with up to 2,048 frames.
We first sample candidate frames at 1 FPS.
If a video contains more than 2,048 candidates, we uniformly select 2,048 frames across the full video.
We set the context length to 262,144 tokens and the maximum number of pixels per frame to 921,600.
The spatial resolution is adjusted to fit the sampled video within the context budget.
We use the same sampled frames and spatial resolution across retention budgets.
   
\noindent\textbf{Evaluation Protocol.}
We evaluate visual token compression at retention budgets of 10\%, 25\%, and 40\%.
For each benchmark, we use its corresponding prompts and evaluation metrics.
We perform greedy decoding using video inputs without audio or subtitles.

\section{Extended Experimental Evaluation}
\label{app:results}



\begin{table}[t]
\centering
\caption{Comparison on LLaVA-Video-7B. Results are accuracy (\%). 
The best and second-best results within each compression budget are 
\textbf{bolded} and \underline{underlined}, respectively.}
\label{tab:llava_video_7b}

\small
\setlength{\tabcolsep}{2pt}
\renewcommand{\arraystretch}{1.0}
\resizebox{\columnwidth}{!}{%
\begin{tabular}{llcccccc}
\toprule
\textbf{Method} & \textbf{Budget} & \textbf{LVBench}
& \textbf{VidMME} & \textbf{LVB} & \textbf{MLVU}
& \textbf{MMVU} & \textbf{Avg.} \\
\midrule

\rowcolor{black!5}
Full Model & \textbf{100\%}
  & 41.64 & 64.52 & 59.61 & 70.15 & 60.16 & 59.22 \\
\midrule
DyCoke
  & & 37.25 & 59.00 & 55.42 & 63.98 & 60.48 & 55.23 \\
HoliTom
  & & \underline{38.41} & \underline{60.00} & 55.35
  & 65.23 & \underline{60.80} & \underline{55.96} \\
EarlyTom
  & & 37.70 & 58.15 & 54.97 & 64.54 & 59.52 & 54.98 \\
FastVID
  & & 35.77 & 58.56 & 53.85 & 62.97 & 58.72 & 53.97 \\
VidCom$^2$ & \multirow{9}{*}{\textbf{10\%}}
  & 35.51 & 55.93 & 50.71 & 60.76 & 57.92 & 52.17 \\
VisionZip
  & & 36.02 & 57.22 & 53.55 & 63.85 & 56.96 & 53.52 \\
SToP
  & & 38.28 & 58.00 & \underline{56.32}
  & \textbf{66.42} & 60.48 & 55.90 \\
UniComp
  & & 36.99 & 59.30 & 55.35 & 66.01 & 58.72 & 55.27 \\
\rowcolor{OursBlue}
\textbf{\rere (Ours)}
  & & \textbf{40.61} & \textbf{60.78} & \textbf{57.07}
  & \underline{66.19} & \textbf{60.96} & \textbf{57.12} \\
\midrule
DyCoke
  & & 39.25 & 60.89 & 56.25 & 67.25 & \textbf{61.76} & 57.08 \\
HoliTom
  & & 39.12 & \underline{62.26} & 57.22 & 67.07 & 61.12 & 57.36 \\
EarlyTom
  & & \underline{39.96} & 61.67 & 56.47 & 66.79 & 60.32 & 57.04 \\
FastVID
  & & 38.54 & 60.74 & 56.39 & 66.33 & 60.32 & 56.46 \\
VidCom$^2$ & \multirow{9}{*}{\textbf{25\%}}
  & 38.41 & 61.00 & 55.80 & 66.28 & 60.80 & 56.46 \\
VisionZip
  & & 39.38 & 61.15 & \underline{57.82} & 67.66 & 59.36 & 57.07 \\
SToP
  & & 39.32 & 60.89 & 57.74 & \textbf{68.26}
  & \textbf{61.76} & \underline{57.59} \\
UniComp
  & & 38.35 & 61.74 & 57.14 & 67.48 & 60.32 & 57.01 \\
\rowcolor{OursBlue}
\textbf{\rere (Ours)}
  & & \textbf{41.38} & \textbf{62.89} & \textbf{59.46}
  & \underline{68.03} & \underline{61.28} & \textbf{58.61} \\
\midrule
DyCoke
  & & 39.83 & 61.59 & 57.67 & 67.99 & 60.96 & 57.61 \\
HoliTom
  & & 39.44 & \underline{62.70} & 58.04 & 68.26
  & \underline{61.12} & 57.91 \\
EarlyTom
  & & \underline{40.28} & 62.15 & 58.19 & 68.03
  & \underline{61.12} & 57.95 \\
FastVID
  & & 39.12 & 61.56 & 57.07 & 66.97 & 60.16 & 56.98 \\
VidCom$^2$ & \multirow{9}{*}{\textbf{40\%}}
  & 39.19 & 62.67 & 57.59 & 67.71 & 60.16 & 57.46 \\
VisionZip
  & & 40.09 & 62.33 & \underline{59.31} & 68.08 & 60.16 & 57.99 \\
SToP
  & & 39.77 & 62.07 & 58.56 & \underline{69.46}
  & \underline{61.12} & \underline{58.20} \\
UniComp
  & & 38.48 & 61.85 & 58.26 & 67.85 & 60.64 & 57.42 \\
\rowcolor{OursBlue}
\textbf{\rere (Ours)}
  & & \textbf{41.51} & \textbf{64.11} & \textbf{59.54}
  & \textbf{69.55} & \textbf{61.28} & \textbf{59.20} \\
\bottomrule
\end{tabular}%
}
\end{table}

\subsection{Cross-Architecture Evaluation on LLaVA}
 \label{app:results-llava}
We evaluate \rere on LLaVA-Video-7B to examine its applicability to a different MLLM architecture.
As shown in Table~\ref{tab:llava_video_7b}, \rere achieves the highest average accuracy among the compression methods at all three retention budgets.
Its average scores are 57.12, 58.61, and 59.20 at 10\%, 25\%, and 40\% retention, exceeding the strongest baseline by 1.16, 1.02, and 1.00 points, respectively.
At 40\% retention, \rere matches the full model's average accuracy, with 59.20 versus 59.22, and ranks first among the compression methods on all five benchmarks.
 
The results also reveal different retention needs across benchmarks.
On LVBench and LongVideoBench, 25\% of the visual tokens already yields scores close to those at 40\% retention.
Increasing the budget from 25\% to 40\% improves LVBench by only 0.13 points and LongVideoBench by 0.08 points.
The same increase improves Video-MME by 1.22 points and MLVU by 1.52 points.
This difference shows that the amount of visual information needed to maintain accuracy varies across video understanding tasks.
\rere remains competitive under more aggressive compression.
At 10\% retention, it reaches 40.61 on LVBench, compared with 41.64 for the full model and 38.41 for the strongest baseline.
On MMVU, it scores 60.96 at 10\% retention and 61.28 at both 25\% and 40\%, exceeding the full model's 60.16 at every budget.
These results show that \rere retains a compact visual representation that supports different video understanding tasks on LLaVA-Video.

\begin{table}[t]
\centering
\caption{Comparison on Qwen3.5-0.8B. Results are accuracy (\%).
The best and second-best results within each compression budget are
\textbf{bolded} and \underline{underlined}, respectively.}
\label{tab:qwen35_08b_additional}

\small
\setlength{\tabcolsep}{2pt}
\renewcommand{\arraystretch}{1.0}
\resizebox{\columnwidth}{!}{%
\begin{tabular}{llcccccc}
\toprule
\textbf{Method} & \textbf{Budget} & \textbf{LVBench}
& \textbf{VidMME} & \textbf{LVB} & \textbf{MLVU}
& \textbf{MMVU} & \textbf{Avg.} \\
\midrule

\rowcolor{black!5}
Full Model & \textbf{100\%}
  & 42.16 & 53.96 & 52.43 & 58.69 & 43.52 & 50.15 \\
\midrule

DyCoke & \multirow{5}{*}{\textbf{10\%}}
  & 38.28 & \underline{51.81} & 49.21
  & 53.63 & 44.16 & 47.42 \\
HoliTom
  & & \underline{38.80} & 50.89 & 51.01
  & 56.49 & 43.36 & 48.11 \\
EarlyTom
  & & 38.22 & 49.59 & \underline{51.53}
  & \underline{57.27} & 44.16 & \underline{48.15} \\
FastVID
  & & 33.57 & 48.04 & 49.21
  & 52.30 & \underline{44.96} & 45.62 \\
\rowcolor{OursBlue}
\textbf{\rere (Ours)}
  & & \textbf{38.86} & \textbf{52.22} & \textbf{52.80}
  & \textbf{57.82} & \textbf{45.12} & \textbf{49.36} \\
\midrule

DyCoke & \multirow{5}{*}{\textbf{25\%}}
  & 39.32 & \underline{53.40} & 51.16
  & 55.80 & 43.84 & 48.70 \\
HoliTom
  & & \underline{40.67} & 52.85 & 52.80
  & \underline{58.83} & 43.04 & 49.64 \\
EarlyTom
  & & 39.77 & 51.81 & \underline{53.10}
  & 58.60 & \textbf{45.92} & \underline{49.84} \\
FastVID
  & & 37.31 & 50.89 & 52.21
  & 57.13 & \underline{45.60} & 48.63 \\
    \rowcolor{OursBlue}
\textbf{\rere (Ours)}
&
& \underline{40.74}
& \underline{53.44}
& \textbf{53.25}
& \textbf{59.61}
& \underline{44.96}
& \textbf{50.40}\\
\midrule

DyCoke & \multirow{5}{*}{\textbf{40\%}}
  & 40.15 & 53.96 & 51.61
  & 57.04 & 43.52 & 49.26 \\
HoliTom
  & & \underline{41.51} & \underline{54.07} & 53.03
  & \underline{59.02} & 42.88 & 50.10 \\
EarlyTom
  & & 40.99 & 52.48 & \textbf{53.70}
  & 58.46 & \underline{45.12} & \underline{50.15} \\
FastVID
  & & 38.41 & 52.78 & 52.13
  & 58.79 & \textbf{46.08} & 49.64 \\
\rowcolor{OursBlue}
\textbf{\rere (Ours)}
  & & \textbf{41.64} & \textbf{54.48} & \underline{53.33}
  & \textbf{59.43} & 44.32 & \textbf{50.64} \\

\bottomrule
\end{tabular}%
}
\end{table}

\begin{table}[t]
\centering
\caption{Comparison on Qwen2.5-VL-7B-Instruct. Results are accuracy
(\%). The best and second-best results within each compression
budget are \textbf{bolded} and \underline{underlined}, respectively.}
\label{tab:qwen25vl_additional}

\small
\setlength{\tabcolsep}{2pt}
\renewcommand{\arraystretch}{1.0}
\resizebox{\columnwidth}{!}{%
\begin{tabular}{llcccccc}
\toprule
\textbf{Method} & \textbf{Budget} & \textbf{LVBench}
& \textbf{VidMME} & \textbf{LVB} & \textbf{MLVU}
& \textbf{MMVU} & \textbf{Avg.} \\
\midrule

\rowcolor{black!5}
& \textbf{100\%}
& 41.19
& 63.88
& 59.54
& 68.20
& 66.40
& 59.84
\\
\midrule

DyCoke & \multirow{5}{*}{\textbf{10\%}}
  & \underline{39.19} & 59.96 & 55.95
  & \textbf{65.34} & \underline{65.12} & 57.11 \\
HoliTom
  & & \textbf{39.64} & 60.11 & 57.52
  & 64.33 & 63.36 & 56.99 \\
EarlyTom
  & & 39.06 & \textbf{61.56} & 55.87
  & 64.18 & \textbf{65.44} & \underline{57.22} \\
FastVID
  & & 37.96 & \textbf{61.56} & \underline{57.59}
  & 63.78 & 62.40 & 56.66 \\
\rowcolor{OursBlue}
\textbf{\rere (Ours)}
&
& 38.22
& \underline{60.56}
& \textbf{58.64}
& \underline{64.42}
& 64.64
& \textbf{57.30} \\

\midrule

DyCoke & \multirow{5}{*}{\textbf{25\%}}
  & \underline{40.99} & 63.89 & 59.24
  & \textbf{69.83} & 64.80 & 59.75 \\
HoliTom
  & & 40.92 & 63.70 & \underline{59.91}
  & \underline{68.77} & 65.12 & 59.68 \\
EarlyTom
  & & 40.80 & 63.63 & 59.01
  & 68.17 & \underline{66.56} & 59.63 \\
FastVID
  & & 40.67 & \underline{64.52} & 59.84
  & 68.40 & 65.44 & \underline{59.77} \\
\rowcolor{OursBlue}
\textbf{\rere (Ours)}
&
& 41.12
& \underline{64.37}
& \underline{59.54}
& 68.40
& \textbf{67.68}
& \textbf{60.22}
  \\
\midrule

DyCoke & \multirow{5}{*}{\textbf{40\%}}
  & 41.32 & 65.67 & \textbf{60.43}
  & \underline{70.52} & \underline{65.76} & \underline{60.74} \\
HoliTom
  & & 41.38 & \underline{65.85} & 60.06
  & 69.55 & 64.32 & 60.23 \\
EarlyTom
  & & 41.06 & 64.63 & 58.94
  & 68.86 & 64.96 & 59.69 \\
FastVID
  & & \underline{41.64} & 65.33 & 59.98
  & 68.77 & 65.44 & 60.23 \\

\rowcolor{OursBlue}
\textbf{\rere (Ours)}
&
& \textbf{42.09}
& \textbf{66.00}
& \textbf{60.36}
& \underline{69.66}
& \textbf{66.88}
& \textbf{61.00} \\
\bottomrule
\end{tabular}%
}
\end{table}

\subsection{Additional Baseline Comparisons}
 \label{app:results-baselines}
\noindent\textbf{Qwen3.5-0.8B.}  Table~\ref{tab:qwen35_08b_additional} extends the main-paper comparison with DyCoke, HoliTom, EarlyTom, and FastVID.
At 10\% retention, \rere achieves an average score of 49.36, compared with 48.15 for the strongest of these baselines.
It also outperforms all four methods on each of the five benchmarks.
On LongVideoBench, \rere reaches 52.80, exceeding both EarlyTom at 51.53 and the full model at 52.43.  This result shows that \rere maintains long-video understanding performance on the lightweight model even when most visual tokens are removed.
 
At higher retention budgets, \rere continues to perform well on average.
It scores 50.40 at 25\% retention and 50.64 at 40\%, exceeding the additional baselines at both budgets.
Combined with the baselines in the main paper, the strongest 40\% result is 50.67 from UniComp, close to \rere's 50.64.
\rere therefore remains competitive across budgets on Qwen3.5-0.8B.
 
\noindent\textbf{Qwen2.5-VL.}
Table~\ref{tab:qwen25vl_additional} adds DyCoke, HoliTom, EarlyTom, and FastVID to the main-paper comparison.
At 25\% retention, \rere achieves an average score of 60.22, compared with 59.77 for the strongest additional baseline, FastVID.
On MMVU, it reaches 67.68, exceeding the best of these baselines by 1.12 points.
At 40\% retention, \rere scores 61.00 on average, while DyCoke reaches 60.74.
DyCoke performs better on MLVU at this budget, scoring 70.52 compared with 69.66 for \rere. 
The comparison on LongVideoBench is particularly clear at 10\% retention.
\rere reaches 58.64, compared with 57.59 for the strongest additional baseline, FastVID.
These results show that \rere maintains competitive performance on Qwen2.5-VL when compared with both query-agnostic and query-aware compression methods.

\begin{figure}[t]
      \centering
      \includegraphics[width=0.95\columnwidth]{
        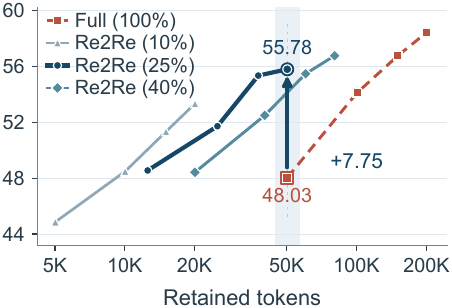
      }
      \caption{
          Frame sampling under a fixed visual token budget. \rere with 512 frames and 25\% retention improves LVBench          accuracy by 7.75 percentage points over 128 frames without          compression, using exactly the same number of visual tokens
          for each video.
          The shaded band and arrow highlight this comparison.
          Each curve uses 128, 256, 384, and 512 frames from left to right.
          All settings use Qwen3.5-9B, with the same selector across          \rere settings.
          The logarithmic horizontal axis reports the mean retained          visual token count over questions.
      }
      \label{fig:frame_sampling_token_selection}
  \end{figure}
\subsection{Evaluation Across Frame Counts}
  \label{sec:frame_sampling_token_selection}
 \label{app:results-frames}
  \rere improves the use of a limited visual token budget by selecting tokens from more densely sampled frames.
  Reducing the number of sampled frames is a simple way to shorten the visual sequence, but it also limits the temporal observations available to the model.
  We instead sample more frames and use \rere to retain a compact subset of their visual tokens.
  This comparison examines whether a given visual token budget is better spent on all tokens from fewer frames or selected tokens from more frames.
 
  We evaluate this trade-off on LVBench using Qwen3.5-9B.
  We vary the input frame count over 128, 256, 384, and 512, and compare full retention with \rere at 10\%, 25\%, and 40\% retention.
  All settings use the same spatial preprocessing policy, prompts, and generation settings.
  We also keep the selector unchanged across frame counts.
  Figure~\ref{fig:frame_sampling_token_selection} plots accuracy against the actual number of retained visual tokens, averaged over evaluation questions.
  This places the comparison in terms of the visual input passed to the LLM.
   At the same visual token count, \rere achieves a \textbf{7.75-point accuracy gain} over retaining all tokens from fewer frames.  The full model with 128 frames reaches 48.03\% accuracy.  With 512 frames and 25\% retention, \rere raises accuracy to 55.78\%.
  The retained token counts match exactly for every video, with an average of 50.2K over questions.
  Thus, the additional temporal observations improve video understanding without increasing the number of visual tokens passed to the LLM.
  A complementary comparison shows that \rere also reaches the same accuracy with fewer tokens:
  512 frames at 40\% retention match the 56.75\% accuracy of the full model with 384 frames, using only 53.3\% as many visual tokens. 
  These results support allocating the visual token budget across a denser set of temporal observations.
  Frame sampling determines which moments are available for token selection.
  \rere then reduces the visual sequence before it enters the LLM.
  Encoding the additional frames increases vision encoding cost, while the final visual token count remains controlled by the retention budget.
  Under this constraint, selecting tokens from more sampled frames provides a more effective representation for video understanding than retaining all tokens from fewer frames.

\begin{figure}[t]
      \centering
      \includegraphics[width=0.95\linewidth]{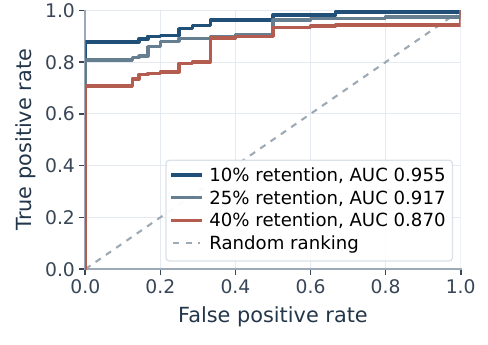}      \caption{Discriminative ability of reconstruction rewards.
ROC curves for distinguishing positive masks (correct QA answers)
from negative masks (incorrect QA answers) using reconstruction
rewards. The AUCs are 0.955, 0.917, and 0.870 at 10\%, 25\%,
and 40\% retention, respectively. The dashed diagonal denotes
random ranking.}      \label{fig:reward_roc}
\end{figure}

\section{Reconstruction Reward Analysis}
\label{app:reward}
\subsection{Ranking and Discrimination}
\label{app:reward-ranking}
We evaluate the reconstruction reward from two perspectives. 
Table~\ref{tab:reward_win_rate} asks how often the tokens selected by Re2Re yield lower reconstruction loss than those selected by a baseline on the same video at the same token budget. Figure~\ref{fig:reward_roc} asks whether token selections that lead to correct answers tend to receive higher rewards than those that lead to incorrect answers.
\begin{table}[t] 
\small
\centering
      \caption{Reward win rate of \rere against baseline methods on LVBench. Results are averaged across videos.}
      \label{tab:reward_win_rate}      \begin{tabular}{cc}          \toprule
          \textbf{Retention Budget} & \textbf{Win Rate} \\
          \midrule
          10\% & 92.58\% \\
          25\% & 91.41\% \\
          40\% & 83.98\% \\          \bottomrule      \end{tabular}
  \end{table}

\noindent\textbf{Reward win rate.}
We compare the visual tokens selected by \rere and baseline methods on the same video. 
For each method, we use the selected tokens to reconstruct the remaining visual features and compute the reconstruction loss. 
\rere wins a comparison if its reconstruction loss is lower than that of the baseline. We report the win rate averaged across all videos from LVBench. 
As shown in Table~\ref{tab:reward_win_rate}, \rere achieves win rates of 92.58\%, 91.41\%, and 83.98\% at retention budgets of 10\%, 25\%, and 40\%, respectively. 
The win rate is higher at lower budgets, where fewer visual tokens are retained. 
These results show that \rere selects tokens that better preserve the information needed to reconstruct the remaining visual features.

\noindent\textbf{Discrimination of positive and negative masks.}
We further examine whether the reward can distinguish token selections associated with different outcomes in video question answering. 
For each retention budget, we collect predictions from \rere and all baselines on LVBench. 
Each observation consists of a video, a question, and a candidate mask. Its score is the reconstruction reward of the mask, and its binary label indicates whether the model answered that question correctly. 
At each retention budget, we compare candidate masks only within the same video and question. For each question with both correct and incorrect responses, we compute an AUC using the reconstruction reward as the score.
We average the question-level ROC curves first within each video and then across videos (Fig. 6). Applying the same averaging procedure to the question-level AUCs yields 0.955, 0.917, and 0.870 at 10\%, 25\%, and 40\% retention, respectively.
The reward therefore assigns higher scores to positive masks than to negative masks in most comparisons. 
Together with the win rate results, this analysis shows that \rere achieves higher rewards and that the reward distinguishes the selected masks according to their QA outcomes.

\begin{table}[t]
\small
  \centering
  \caption{Comparison of APeT and \rere, and analysis of alternative rewards for selector training. Results are accuracy (\%) on Qwen3.5-9B with up to 128 frames. The APeT reward selector is trained on the same training data,
  while the caption reward selector is trained on Kinetics-400 and LLaVA-Video captions.}
  \label{tab:reconstruction_reward_analysis}
  \setlength{\tabcolsep}{4pt}
  \begin{tabular}{lcccc}
  \toprule
  & \multicolumn{2}{c}{\textbf{LVBench}}
  & \multicolumn{2}{c}{\textbf{Video-MME}} \\
  \cmidrule(lr){2-3} \cmidrule(lr){4-5}
  \textbf{Method / Reward} & \textbf{10\%} & \textbf{40\%} & \textbf{10\%} & \textbf{40\%} \\
  \midrule
  APeT                       & 41.32 & 46.87 & 64.07 & 69.85 \\
  \rere (Ours)                      & \textbf{45.19} & \textbf{49.45}
                             & \textbf{68.78} & \textbf{71.37} \\
  \midrule
  Recon. $\rightarrow$ Coverage Reward
                             & 43.32 & 43.83 & 64.11 & 66.03 \\
  Recon. $\rightarrow$ APeT Reward
                             & 44.42 & 47.19 & 68.52 & 70.63 \\
  Recon. $\rightarrow$ Caption Reward
                             & 44.35 & 46.68 & 66.15 & 70.59 \\
  \bottomrule
  \end{tabular}
  \end{table}

\subsection{Learned Reconstruction vs.\ Heuristic Approximation}
 \label{app:reward-approximation}
We first compare \rere with APeT~\cite{Ma_2026_CVPR}, a token compression method that uses linear approximation to identify informative visual tokens. This comparison examines two ways to use feature reconstruction for compression. APeT selects a set of basis tokens and approximates the remaining features from this basis. 
It uses the approximation error to identify tokens that are poorly represented by the basis, then merges similar tokens around the selected centers. These operations are applied directly during inference.

\rere instead learns token selection from reconstruction. We pretrain a reconstruction model to predict discarded visual features from a retained subset. The reconstruction error provides a reward for training the selector. At inference, the trained selector scores the visual tokens and passes the retained original features to the LLM. The reconstruction model is no longer needed.
 
We evaluate both methods on LVBench and Video-MME using Qwen3.5-9B. We sample up to 128 frames per video and compare the methods at 10\% and 40\% token retention. As shown in Table~\ref{tab:reconstruction_reward_analysis}, \rere achieves higher accuracy on both benchmarks at both budgets. At 10\% retention, \rere reaches 45.19\% on LVBench and 68.78\% on Video-MME, compared with 41.32\% and 64.07\% for APeT. At 40\% retention, \rere reaches 49.45\% and 71.37\%, exceeding APeT by 2.58 and 1.52 points, respectively. These results show that the selector trained with feature reconstruction rewards retains visual information that supports video understanding across both retention budgets.

\subsection{Alternative Reward Signals}
 \label{app:reward-alternative}
 We further compare feature reconstruction with alternative rewards for training the selector. These rewards evaluate different properties of a retained token subset. The coverage reward measures the similarity between each discarded token and its nearest retained token. The APeT reward uses the retained features to linearly approximate the discarded features and scores the subset by its approximation error.

We attempted to reproduce SCORE~\cite{wang2026dynamic}, but were unable to obtain comparable results. Following SCORE's caption-generation procedure, we used a stronger model, Qwen3.8-27B, to generate captions for videos from Kinetics-400 and LLaVA-Video-178K. 
We then used these captions to train our selector by replacing our reconstruction reward with a caption reward. 
Similar to SCORE, this reward evaluates the retained visual tokens through the model's weighted cross-entropy on a video caption. 
Our reconstruction reward instead uses a pretrained reconstruction model to predict the discarded visual features from the retained subset.

We evaluate the resulting selectors on LVBench and Video-MME at 10\% and 40\% retention. The APeT reward selector is trained on the same training data, while the caption reward selector is trained using the generated captions from Kinetics-400 and LLaVA-Video-178K.
As shown in Table~\ref{tab:reconstruction_reward_analysis}, \rere achieves the highest accuracy across both benchmarks and budgets. At 40\% retention, \rere reaches 49.45\% on LVBench, compared with 43.83\%, 47.19\%, and 46.68\% for the coverage, APeT, and caption rewards, respectively. On Video-MME, \rere reaches 71.37\%, compared with 66.03\%, 70.63\%, and 70.59\%.

 
At 10\% retention, \rere achieves 45.19\% on LVBench and 68.78\% on Video-MME. It also outperforms the three alternative rewards on both benchmarks. These results show that feature reconstruction provides an effective signal for learning token selection. Unlike the caption reward, it trains the selector using visual features without requiring caption annotations.

\section{Cross-Scale Transfer}
\label{app:transfer}

\begin{table}[t]
  \centering
  \small
  \caption{Selector transfer from Qwen3.5-0.8B to 35B-A3B.
  Results are LVBench accuracy (\%). The transferred selector
  approaches the target-trained selector at 25\% and 40\% retention,
  with 0.20 seconds of additional vision encoding per video.
  Baseline GPU times are estimates averaged across the three budgets.}
  \label{tab:mask_transfer}

  \setlength{\tabcolsep}{3.5pt}
  \renewcommand{\arraystretch}{1.0}
  \resizebox{\columnwidth}{!}{%
  \begin{tabular}{@{}lcccccc@{}}
    \toprule
    \multirow{2}{*}{\textbf{Selector}}
    & \multirow{2}{*}{%
        \shortstack{\textbf{Target}\\[-1pt]\textbf{training}}}
    & \multicolumn{3}{c}{\textbf{Accuracy (\%)}}
    & \multirow{2}{*}{%
        \shortstack{\textbf{Extra ViT}\\[-1pt]\textbf{(s/video)}}}
    & \multirow{2}{*}{%
        \shortstack{\textbf{GPU total}\\[-1pt]\textbf{(s/query)}}} \\
    \cmidrule(lr){3-5}
    & & \textbf{10\%} & \textbf{25\%} & \textbf{40\%} & & \\
    \midrule

    SToP
    & \(\times\)
    & 45.32
    & 48.48
    & 48.93
    & --
    & 1.76 \\

    UniComp
    & \(\times\)
    & 48.29
    & 50.94
    & 51.00
    & --
    & 1.85 \\

    DyCoke
    & \(\times\)
    & \underline{48.68}
    & 51.13
    & \underline{52.23}
    & --
    & \underline{1.74} \\

    VisionZip
    & \(\times\)
    & 44.22
    & 51.07
    & 52.16
    & --
    & 1.77 \\

    \midrule

    35B-A3B selector
    & \(\checkmark\)
    & \textbf{50.29}
    & \textbf{51.52}
    & \underline{52.23}
    & --
    & \textbf{1.54} \\

    0.8B selector + mask transfer
    & \(\times\)
    & 48.10
    & \underline{51.07}
    & \textbf{52.29}
    & 0.20
    & \underline{1.74} \\

    \bottomrule
  \end{tabular}%
}
\end{table}

  \begin{figure*}[t]
      \centering      \includegraphics[width=\textwidth]{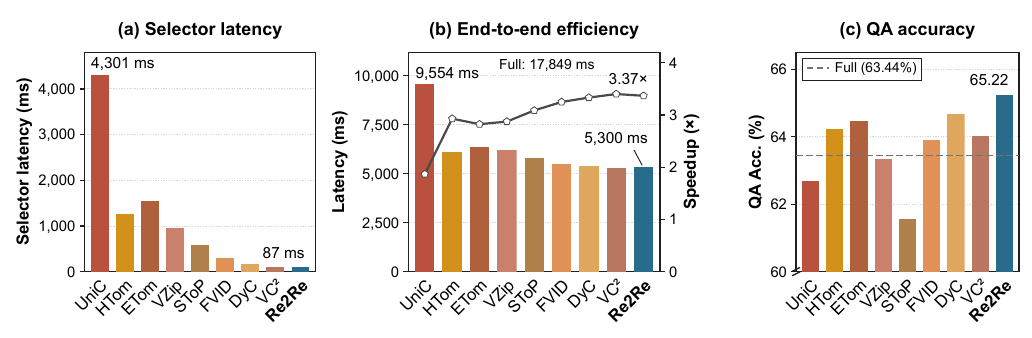}
 
      \vspace{4pt}
 
      \includegraphics[width=\textwidth]{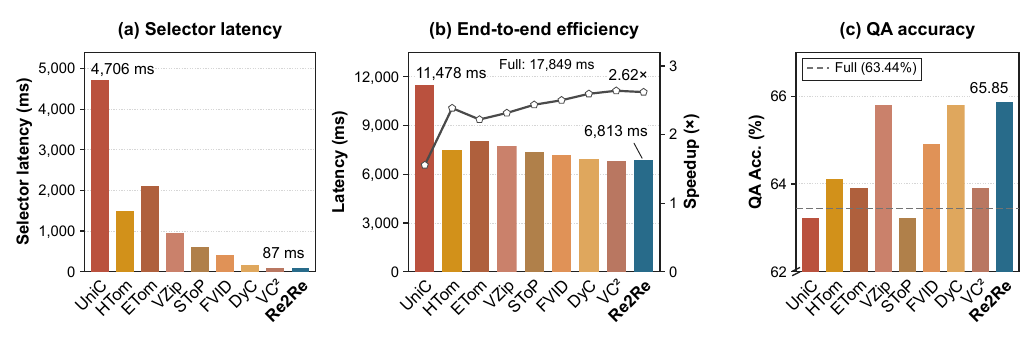}
 
      \caption{
      Efficiency and accuracy comparison on Video-MME Long with Qwen3.5-9B.
      The top and bottom rows show results at 25\% and 40\% token retention, respectively.
      Each row compares compression latency, model end-to-end latency, and QA accuracy.
      }
      \label{fig:efficiency_budgets}
  \end{figure*}

Qwen3.5 models at different scales use different vision encoders and produce visual features of different dimensions. 
A selector trained on the 0.8B features therefore cannot be directly applied to the 35B-A3B features.
We address this mismatch by transferring the selection mask between their aligned spatiotemporal grids. 
For each video, the 0.8B vision encoder and selector identify the token positions to retain. We then use these positions to select the 35B-A3B features and pass them to its LLM with their original positions. This process requires no training on the target model. 
The additional 0.8B vision encoder has only 101M parameters, compared with 447M for the 35B-A3B vision encoder, and runs once per video.

We train a native selector for Qwen3.5-35B-A3B using the same two-stage procedure. We first train a visual reconstruction model on features from its vision encoder, then use the reconstruction reward to train the selector. 
Table~\ref{tab:mask_transfer} compares this selector with the transferred 0.8B selector and four baselines on LVBench. 
At 25\% retention, the transferred selector reaches 51.07\%, within 0.45 points of the native selector. 
At 40\% retention, it reaches 52.29\%, slightly exceeding both the native selector and all four baselines. 
At 10\% retention, the transferred selector scores 48.10\%, while the native selector reaches 50.29\%. 
These results show that the transferred selector maintains accuracy close to the native selector at 25\% and 40\% retention, without training a selector on the target model.

Mask transfer requires an additional pass through the 0.8B vision encoder, adding 0.20 seconds per video. 
Under the unamortized per-query accounting used in Table~\ref{tab:mask_transfer}, this overhead increases the estimated GPU processing time from 1.54 to 1.74 seconds per query. 
For multiple questions about the same video, the source features and the query-agnostic selection mask can be reused. 
Consequently, amortizing this one-time overhead across multiple questions can further improve per-query inference efficiency.
 

\section{Efficiency Analysis}
\label{app:efficiency}

\subsection{Efficiency Measurement}
\label{app:efficiency-measurement}
\begin{table*}[t]
  \centering
  \caption{
  Latency breakdown on Video-MME Long with Qwen3.5-9B.  All compression methods use a target retention budget of 10\%.
  Latency is reported in milliseconds per video.
  Speedup is measured relative to the full model's end-to-end latency.
  }
  \label{tab:efficiency_breakdown}
  \small
  \begin{tabular}{lrrrrr}
  \toprule
  \textbf{Method}
  & \textbf{Vision Encoder}
  & \textbf{Compression}
  & \textbf{LLM Prefill}  & \textbf{Model End-to-End}
  & \textbf{Speedup} \\
  \midrule
  \rowcolor{gray!15}  Full Model   & 3,009 & --    & 14,555 & 17,849 & \(1.00\times\) \\
  \midrule
  DyCoke       & 3,011 & 161   & 759 & 4,194 & \(4.26\times\) \\
  HoliTom      & 3,007 & 1,007 & 694 & 4,942 & \(3.61\times\) \\
  EarlyTom     & 3,411 & 952   & 679 & 4,627 & \(3.86\times\) \\
  FastVID      & 3,015 & 202   & 755 & 4,247 & \(4.20\times\) \\
  VidCom\(^2\) & 2,990 & 98    & 762  & 4,577 & \(3.90\times\) \\
  VisionZip    & 3,054 & 952   & 751 & 5,085 & \(3.51\times\) \\
  SToP         & 3,006 & 505   & 757 & 4,542 & \(3.93\times\) \\
  UniComp      & 3,038 & 3,114 & 756 & 7,215 & \(2.47\times\) \\
  \midrule
  \rowcolor{OursBlue}
  \textbf{\rere (Ours)}               & 2,995 & 87    & 761 & 4,129 & \(4.32\times\) \\
  \bottomrule
  \end{tabular}
  \end{table*}
 
We measure inference efficiency on Video-MME Long using Qwen3.5-9B on the same GPU for \rere and all baselines.
For latency measurement, we select one question per video.
We sample candidate frames at 1 FPS and use up to 2,048 frames per video, with a maximum context length of 262,144 tokens.
We report accuracy on the full Video-MME Long subset, which contains 300 videos and 900 questions.
 
We measure compression latency, LLM prefill latency, and model end-to-end latency.  Compression latency includes token scoring and the operations used to select or merge tokens.
Model end-to-end latency covers visual encoding, compression, input packing, LLM prefill, and decoding.
Video loading, decoding, and CPU preprocessing are excluded from the latency measurement.
We average latency over the measured videos and compute speedup relative to the average model end-to-end latency of the full model.

\subsection{Latency Breakdown}
 \label{app:efficiency-latency}
\noindent\textbf{Inference Latency.}
Table~\ref{tab:efficiency_breakdown} reports the latency of each method at a 10\% retention budget.
\rere reduces the LLM prefill latency from 14,555 ms to 761 ms, achieving a \(19.13\times\) prefill speedup over the full model.
The model end-to-end latency decreases from 17,849 ms to 4,129 ms, corresponding to a \(4.32\times\) speedup.
Vision encoding takes 2,995 ms for \rere and 3,009 ms for the full model.
As a result, vision encoding accounts for most of the remaining latency after compression.
 
\noindent\textbf{Compression Overhead.}
\rere requires 87 ms to score and select visual tokens.  This is lower than the compression latency of the compared baselines, which ranges from 98 ms for VidCom\(^2\) to 3,114 ms for UniComp.
FastVID and DyCoke require 202 ms and 161 ms, respectively.
Although these methods have prefill latencies close to that of \rere, their model end-to-end latencies are 4,247 ms and 4,194 ms, compared with 4,129 ms for \rere.
These results show that compression latency contributes to the overall inference cost alongside the number of retained visual tokens.

\subsection{Efficiency Across Retention Budgets}
 \label{app:efficiency-budgets}
Figure~\ref{fig:efficiency_budgets} compares the compression latency, model end-to-end latency, and QA accuracy of \rere and the baselines at 25\% and 40\% retention.
At 25\% retention, \rere achieves a \(3.37\times\) end-to-end speedup over the full model while reaching 65.22\% accuracy, compared with 63.44\% for the full model.
At 40\% retention, \rere achieves a \(2.62\times\) speedup and 65.85\% accuracy.
Together with the 10\% results in the main paper, these comparisons show that \rere reduces inference latency while maintaining accuracy across all three budgets.
 
The compression latency of \rere remains approximately 87 ms at both 25\% and 40\% retention. At 25\% retention, VidCom\(^2\) achieves a similar end-to-end speedup of \(3.40\times\) with 64.00\% accuracy.
At 40\% retention, \rere reaches 65.85\% accuracy, while VisionZip and DyCoke each reach 65.78\%.
\rere also has lower compression latency than both methods.
These results show the efficiency and accuracy trade-offs across methods at different retention budgets.

\section{Statistical Significance of Accuracy Gains}
\label{app:statistical_significance}
\begin{figure}[t]
    \centering
    \includegraphics[width=0.9\columnwidth]{
        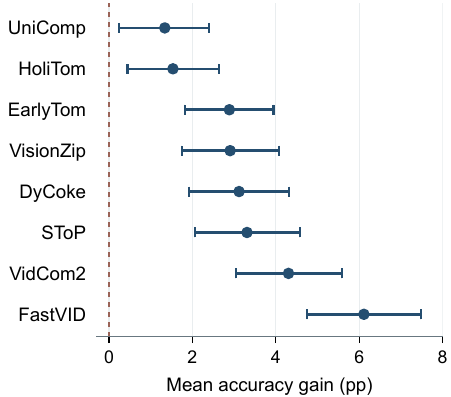
    }
    \caption{
        Re2Re achieves a positive mean accuracy gain over all eight
        baselines on Qwen3.5-9B.
        Points show the accuracy difference averaged equally across
        the five benchmarks.
        Horizontal bars show Bonferroni-adjusted paired video-bootstrap
        intervals with a nominal simultaneous confidence level of 95\%.
        All intervals lie above the dashed zero-difference line.
    }
    \label{fig:bootstrap_10_all_baselines}
\end{figure}

We assess the statistical significance of Re2Re's accuracy gains under
aggressive compression. 
The analysis compares Re2Re with all eight baselines on LVBench,
Video-MME, LongVideoBench, MLVU, and MMVU.

We use the saved question-level predictions from the main experiments,
covering 8,385 questions across the five benchmarks.
Questions from the same video share visual content.
We therefore use videos as the resampling unit and keep their questions
together.
For each bootstrap replicate, we independently sample videos with
replacement within each dataset.
The number of sampled videos equals the original video count of that
dataset.
Each time a video is sampled, all its questions enter the evaluation
set together.
Re2Re and all eight baselines use the same sampled videos, including
repeated draws.
This pairing keeps the video content and question sets matched across
methods in every comparison.

For each resampled dataset, we compute accuracy as the total number
of correct predictions divided by the total number of questions.
We then average the five dataset accuracies with equal weight and
calculate the difference between Re2Re and each baseline.
All differences are computed before rounding.
Repeating this procedure 50,000 times gives a bootstrap distribution
of the mean accuracy difference for each baseline.

We construct percentile confidence intervals from these distributions
and apply Bonferroni correction across the eight comparisons.
Each interval is computed at a 99.375\% confidence level.
Together, these intervals provide a nominal simultaneous confidence
level of 95\% across all eight baseline comparisons.

As shown in Fig.~\ref{fig:bootstrap_10_all_baselines}, all eight
corrected confidence intervals lie entirely above zero.
Re2Re improves mean accuracy over UniComp, the strongest baseline
at this budget, by 1.34 percentage points.
The corresponding corrected interval is $[0.24,\,2.40]$.
The gain over HoliTom is 1.53 percentage points, with a corrected
interval of $[0.44,\,2.63]$.
The positive lower bounds show that the advantage remains supported
even against the two closest competitors after accounting for
multiple comparisons.

These results provide statistical support for Re2Re's overall accuracy
advantage under aggressive compression.
Its mean accuracy
remains significantly higher than that of all eight baselines
under paired video resampling.

\section{Qualitative Analysis and Prompts}
\label{app:qualitative}

\subsection{Qualitative Results}
\label{app:qualitative_results}
We compare methods on LVBench using Qwen3.5-9B at a 25\% token
retention budget.

\begin{figure*}[tp]
    \centering
    \includegraphics[width=0.98\textwidth]{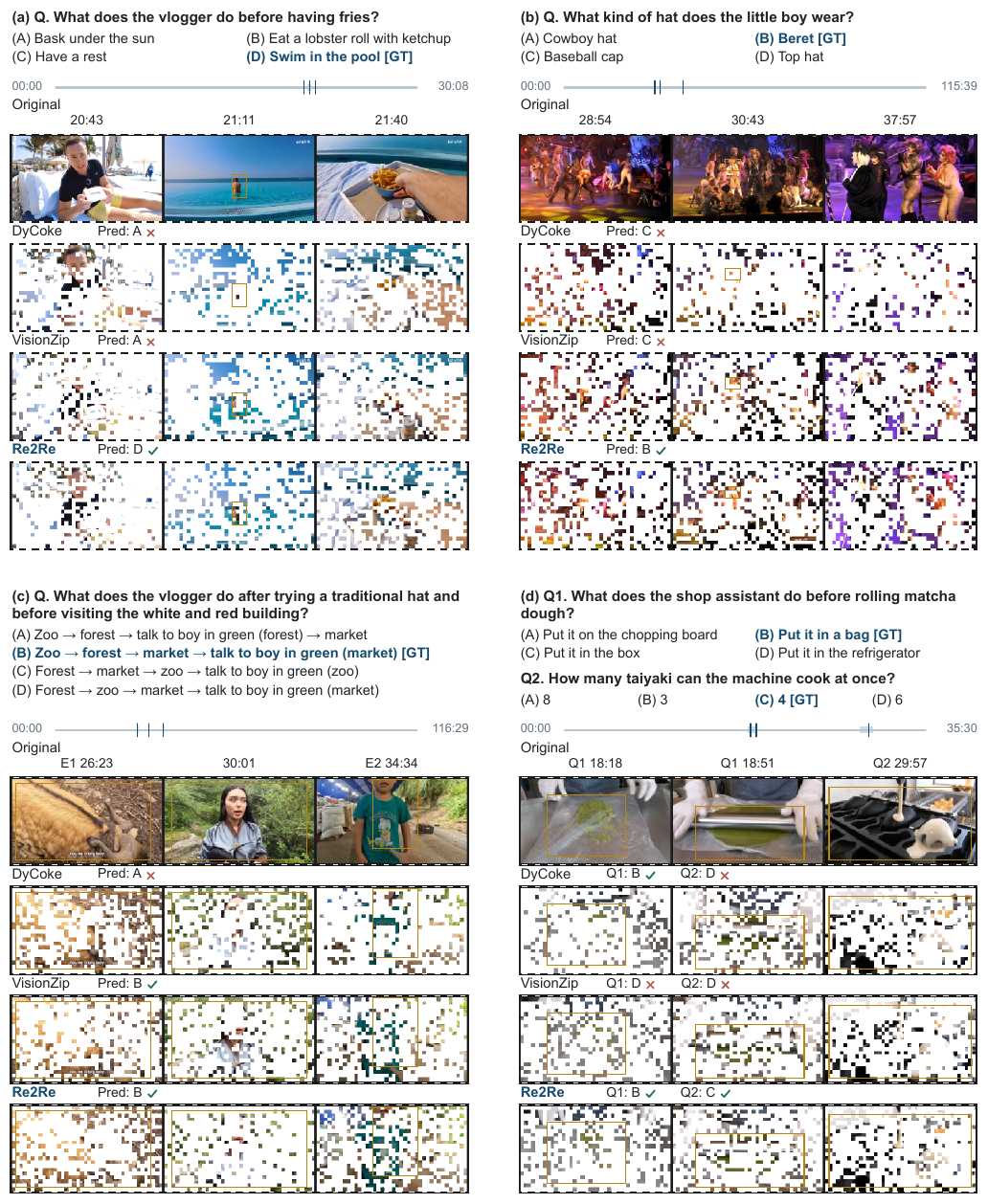}
    \caption{
        \rere answers all five questions correctly in four selected
        LVBench cases at a 25\% retention budget.
        The panels cover (a) a brief event, (b) an object detail,
        (c) temporal order, and (d) two questions sharing the same
        token retention mask.
        Gold boxes mark relevant visual regions.
    }
    \label{fig:case_study_qa}
\end{figure*}

\noindent\textbf{Question-level evidence.}
\rere retains information for brief events, visual details, and temporal order on LVBench at a 25\% token retention budget.
In Figure~\ref{fig:case_study_qa}(a), for the question on what the vlogger does before having fries in a 30:08 video, \rere preserves tokens around the pool frame (21:11) and selects option D (\emph{Swim in the pool}), whereas DyCoke and VisionZip predict option A (\emph{Bask under the sun}).
In Figure~\ref{fig:case_study_qa}(b), for the hat worn by the little boy in a 115:39 video, \rere retains tokens on the boy's head around 30:43 and selects option B (\emph{Beret}), while both DyCoke and VisionZip predict option C (\emph{Baseball cap}).
In Figure~\ref{fig:case_study_qa}(c), which asks about the vlogger's sequence of actions between trying a traditional hat and visiting the white and red building across a 116:29 video (with shown frames spanning E1 at 26:23, 30:01, and E2 at 34:34), both \rere and VisionZip predict the ground-truth order B (\emph{Zoo $\rightarrow$ forest $\rightarrow$ market $\rightarrow$ talk to boy in green (market)}), while DyCoke predicts option A.
In addition, a single query-agnostic subset supports multiple questions on the same video: in Figure~\ref{fig:case_study_qa}(d) (35:30 video), \rere uses one retention mask to answer both Q1 (\emph{Put it in a bag}, option B) and Q2 (\emph{4} taiyaki cooked at once, option C) correctly, whereas DyCoke answers Q1 (B) but misses Q2 (D), and VisionZip misses both (D and D).


\begin{figure*}[t]
    \centering
    \includegraphics[width=\textwidth]{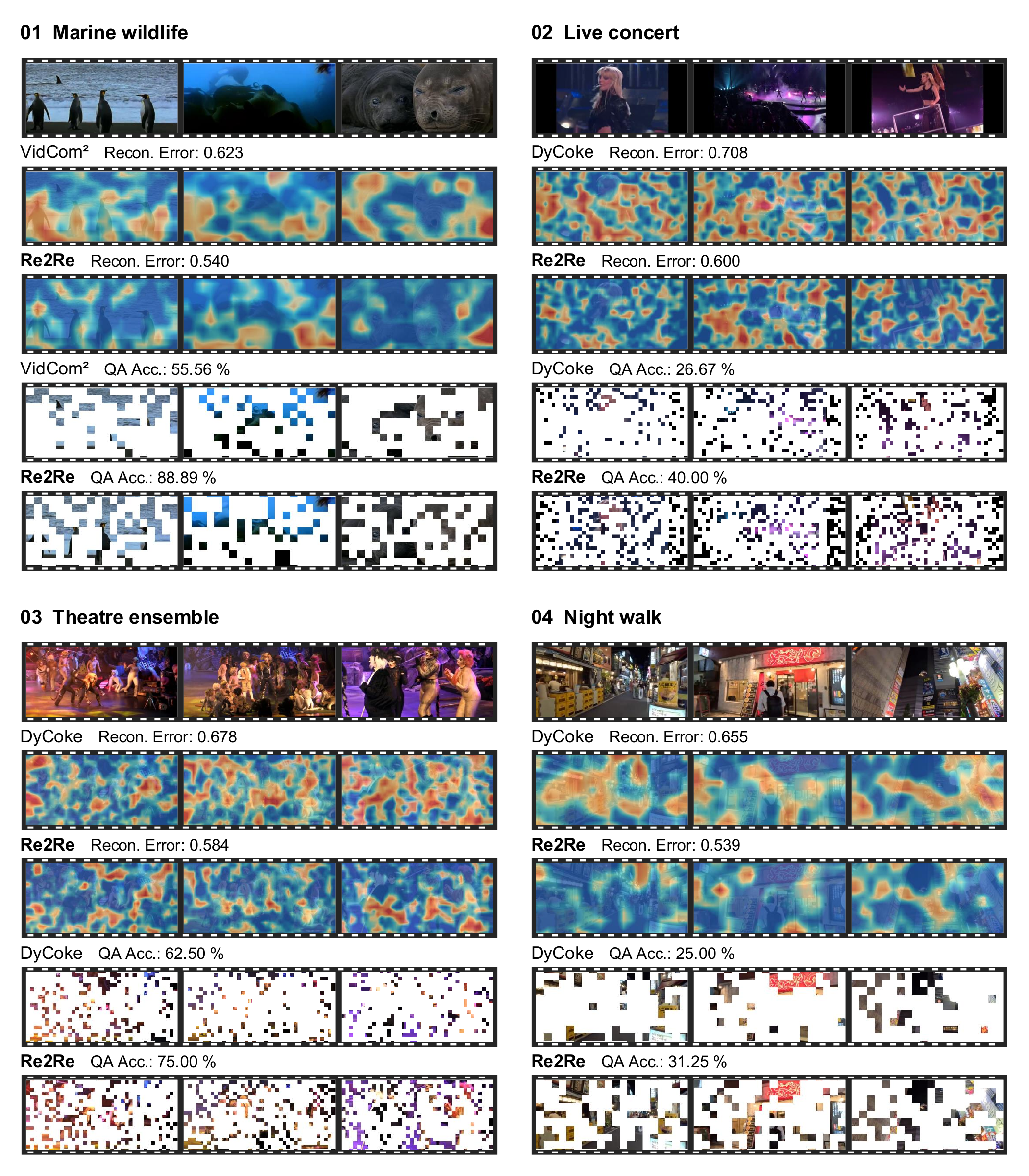}
    \caption{
        \rere achieves lower reconstruction error and higher video QA
        accuracy on wildlife, performance, and travel examples from
        LVBench at a 25\% token budget.
    }
    \label{fig:case_study_1}
\end{figure*}

\begin{figure*}[t]
    \centering
    \includegraphics[width=\textwidth]{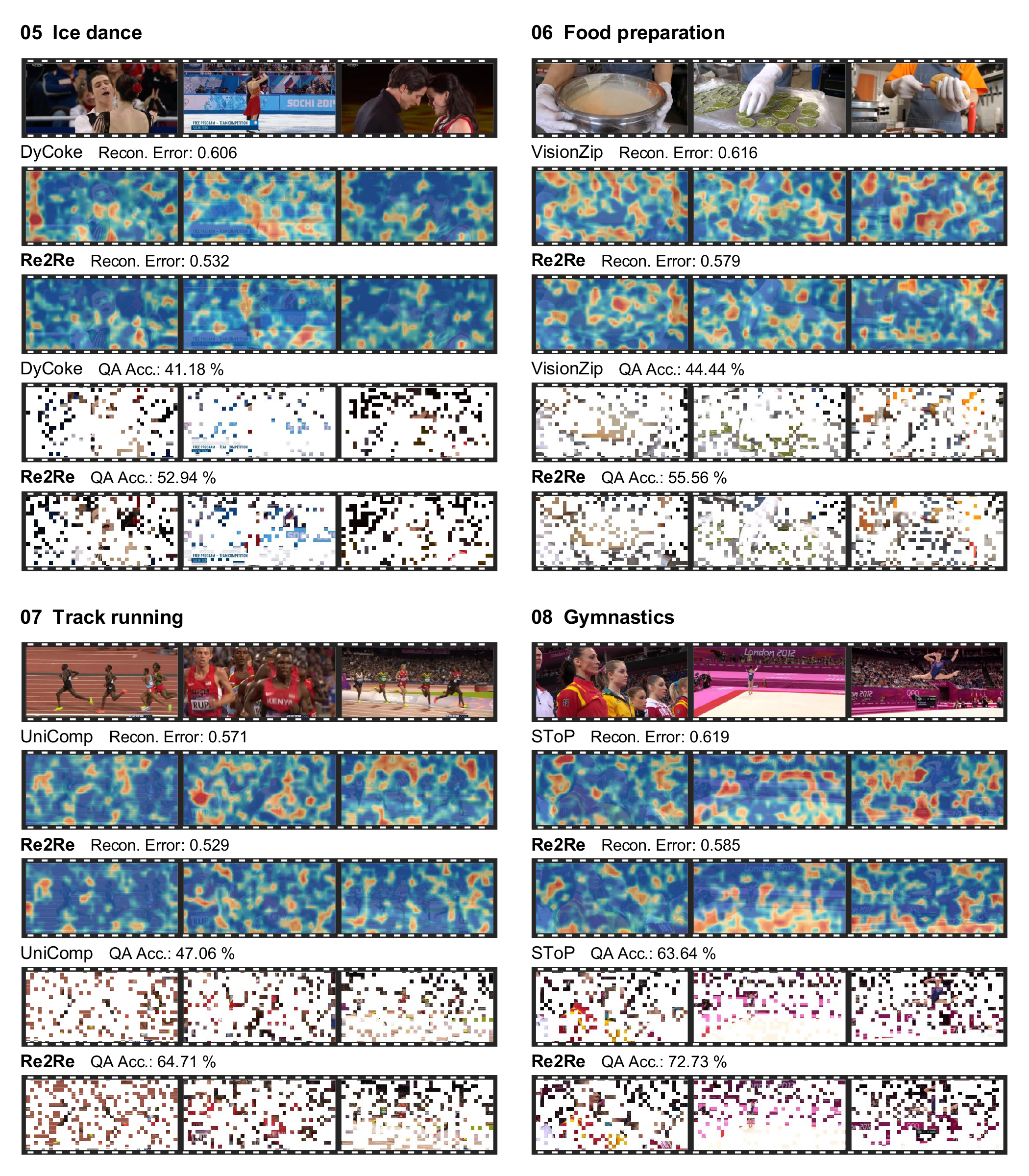}
    \caption{
        \rere improves reconstruction quality and video QA accuracy
        on ice dance, food preparation, track running, and gymnastics
        examples from LVBench at a 25\% token budget.
    }
    \label{fig:case_study_2}
\end{figure*}

\noindent\textbf{Reconstruction quality and video QA.}
\rere achieves lower reconstruction error and higher video QA
accuracy than the compared baseline across all eight LVBench
cases in Figures~\ref{fig:case_study_1} and~\ref{fig:case_study_2}
at a 25\% token retention budget.
Each case displays original frames, feature reconstruction error
heatmaps, and token retention masks, with reconstruction errors
averaged over the displayed frames and video QA accuracy computed
over all questions for that video.

Across these cases, \rere reduces high-error regions over both
foreground subjects and surrounding scenes.
In Figure~\ref{fig:case_study_1}, on \emph{01 Marine wildlife},
\rere lowers mean reconstruction error from 0.623 to 0.540 and
raises video QA accuracy from 55.56\% to 88.89\% compared with
VidCom$^2$.
On \emph{02 Live concert}, \rere reduces error from 0.708 to 0.600
and improves accuracy from 26.67\% to 40.00\% over DyCoke.
On \emph{03 Theatre ensemble}, \rere reduces error from 0.678 to
0.584 and increases accuracy from 62.50\% to 75.00\% over DyCoke.
On \emph{04 Night walk}, \rere lowers error across streets and
storefronts from 0.655 to 0.539 while raising accuracy from
25.00\% to 31.25\% compared with DyCoke.

Figure~\ref{fig:case_study_2} shows consistent gains on the
remaining four cases.
On \emph{05 Ice dance}, \rere decreases mean reconstruction error
from 0.606 to 0.532 and improves video QA accuracy from 41.18\%
to 52.94\% over DyCoke.
On \emph{06 Food preparation}, \rere lowers error from 0.616 to
0.579 and raises accuracy from 44.44\% to 55.56\% compared with
VisionZip.
On \emph{07 Track running}, \rere reduces error from 0.571 to
0.529 and improves accuracy from 47.06\% to 64.71\% over
UniComp.
On \emph{08 Gymnastics}, \rere lowers error from 0.619 to 0.585
and increases accuracy from 63.64\% to 72.73\% compared with
SToP.
Together, these eight cases show that lower feature
reconstruction error aligns with higher video QA accuracy across
diverse scenes and compression baselines.




\subsection{Evaluation Prompts}
\label{app:prompts}
Table~\ref{tab:benchmark_prompts} lists the prompt templates and system messages used across the five video understanding benchmarks in the Qwen3.5 evaluation for \rere and all compared baselines. Each benchmark follows its official multiple-choice formatting and answer-extraction rules under greedy decoding without audio or subtitles.

\section{Limitations}
\label{limitations}
In our main experiments, we compare \rere against representative, influential, and well-maintained open-source visual token compression methods rather than an exhaustive set of all existing approaches. 
In the appendix, we report our attempt to reproduce SCORE; due to missing public code and incomplete implementation details, an exact reproduction was not feasible, so we instead evaluate a caption-reward baseline built upon our framework. 
While \rere achieves strong performance across mainstream multimodal large language models, compute constraints prevented us from conducting experiments on models larger than Qwen3.5-35B-A3B.

\begin{table*}[p]
  \centering
  \small
  \setlength{\tabcolsep}{8pt}
  \setlength{\aboverulesep}{0pt}
  \setlength{\belowrulesep}{0pt}
  \renewcommand{\arraystretch}{1.12}
\caption{Prompt templates for the five video understanding
  benchmarks used in the Qwen3.5 evaluation for \rere and all baselines. Bracketed text
  denotes a placeholder. The video is provided as a multimodal
  input. Video-MME, LongVideoBench, MLVU, and MMVU use the system
  message ``You are a helpful assistant.'' LVBench uses no
  system message.}
  \begin{tabular}{
    >{\raggedright\arraybackslash}
    p{\dimexpr\textwidth-2\tabcolsep\relax}
  }
    \toprule[0.8pt]

    \rowcolor{gray!15}
    \textbf{\textit{LVBench}} \\
    \midrule[0.35pt]
    \addlinespace[3pt]

    \textit{[Video input]}\newline
    \textit{[Question]}\newline
    (A) \textit{[Option A]}\newline
    (B) \textit{[Option B]}\newline
    (C) \textit{[Option C]}\newline
    (D) \textit{[Option D]}\newline
    Answer with only the letter of the correct option: A, B, C, or D.
    \\[4pt]

    \midrule[0.5pt]
    \rowcolor{gray!15}
    \textbf{\textit{Video-MME}} \\
    \midrule[0.35pt]
    \addlinespace[3pt]

    \textit{[Video input]}\newline
    Question: \textit{[Question]}\newline
    Options:\newline
    A. \textit{[Option A]}\newline
    B. \textit{[Option B]}\newline
    C. \textit{[Option C]}\newline
    D. \textit{[Option D]}\newline
    Answer with the option letter only.
    \\[4pt]

    \midrule[0.5pt]
    \rowcolor{gray!15}
    \textbf{\textit{LongVideoBench}} \\
    \midrule[0.35pt]
    \addlinespace[3pt]

    \textit{[Video input]}\newline
    \textit{[Question]}\newline
    A. \textit{[Option A]}\newline
    B. \textit{[Option B]}\newline
    C. \textit{[Option C]}\newline
    D. \textit{[Option D, if provided]}\newline
    E. \textit{[Option E, if provided]}\newline
    Answer with the option's letter from the given choices directly.\newline
    If you output any additional text, end with a separate line
    in the format ``Final answer: X'', where X is the letter
    of your chosen option.
    \\[4pt]

    \midrule[0.5pt]
    \rowcolor{gray!15}
    \textbf{\textit{MLVU}} \\
    \midrule[0.35pt]
    \addlinespace[3pt]

    \textit{[Video input]}\newline
    \textit{[Question]}\newline
    (A) \textit{[Option A]}\newline
    (B) \textit{[Option B]}\newline
    (C) \textit{[Option C]}\newline
    (D) \textit{[Option D]}\newline
    Select the correct option.\newline
    On the first line, output exactly one uppercase letter:
    A, B, C, or D.\newline
    Do not include any other text on that line.\newline
    A single-letter answer is sufficient. If you include an explanation,
    start it on a new line after the answer.
    \\[4pt]

    \midrule[0.5pt]
    \rowcolor{gray!15}
    \textbf{\textit{MMVU}} \\
    \midrule[0.35pt]
    \addlinespace[3pt]

    \textit{[Video input]}\newline
    Question: \textit{[Question]}\newline
    A: \textit{[Option A]}\newline
    B: \textit{[Option B]}\newline
    C: \textit{[Option C]}\newline
    D: \textit{[Option D]}\newline
    E: \textit{[Option E]}\newline
    Do not generate any intermediate reasoning process.
    Answer directly with the option letter from the given choices.
    \\[4pt]

    \bottomrule[0.8pt]
  \end{tabular}

  \label{tab:benchmark_prompts}
\end{table*}

\end{document}